\documentclass[10pt,twocolumn,letterpaper]{article}
\usepackage[T1]{fontenc}
\usepackage[pagenumbers]{cvpr}
\usepackage{microtype}
\usepackage{cuted} %

\ifdefined\pdfminorversion
\fi
\ifdefined\XeTeXversion
  \AtBeginDvi{}
\fi

\newcommand{\overviewfigure}{%
\begin{strip}
\vspace*{-40pt}
  \centering
  \includegraphics[width=\textwidth,page=1]{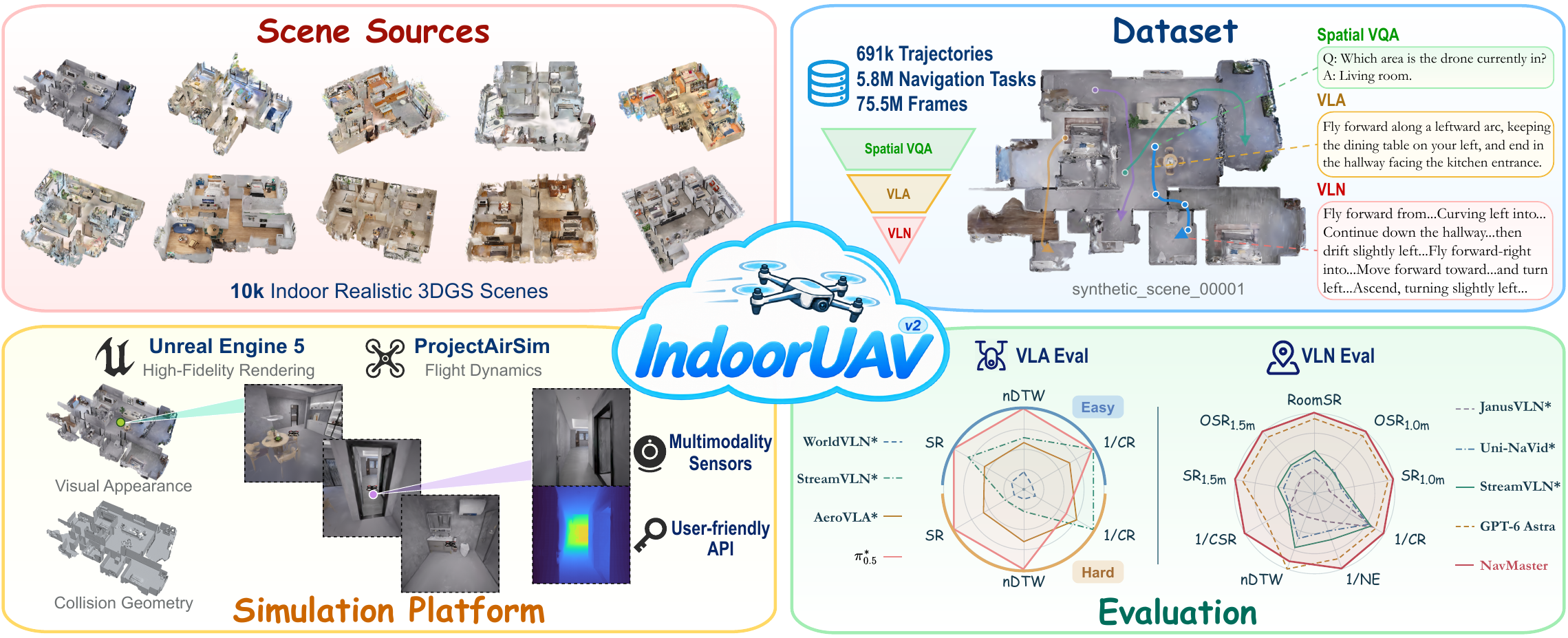}
  \captionsetup{hypcap=false}
  \captionof{figure}{Overview of \textbf{IndoorUAV-v2}, an integrated framework for indoor aerial vision-language navigation. It encompasses high-fidelity 3DGS scene reconstruction with aligned collision geometry, physics-based flight simulation, large-scale dataset construction with hierarchical instruction annotation, and comprehensive evaluation of state-of-the-art VLN and VLA baselines.}
  \label{fig:overview} 
\end{strip}
}
\newcommand{\reconstructionfigure}{%
\begin{figure}[t]
  \centering
  \includegraphics[width=\linewidth]{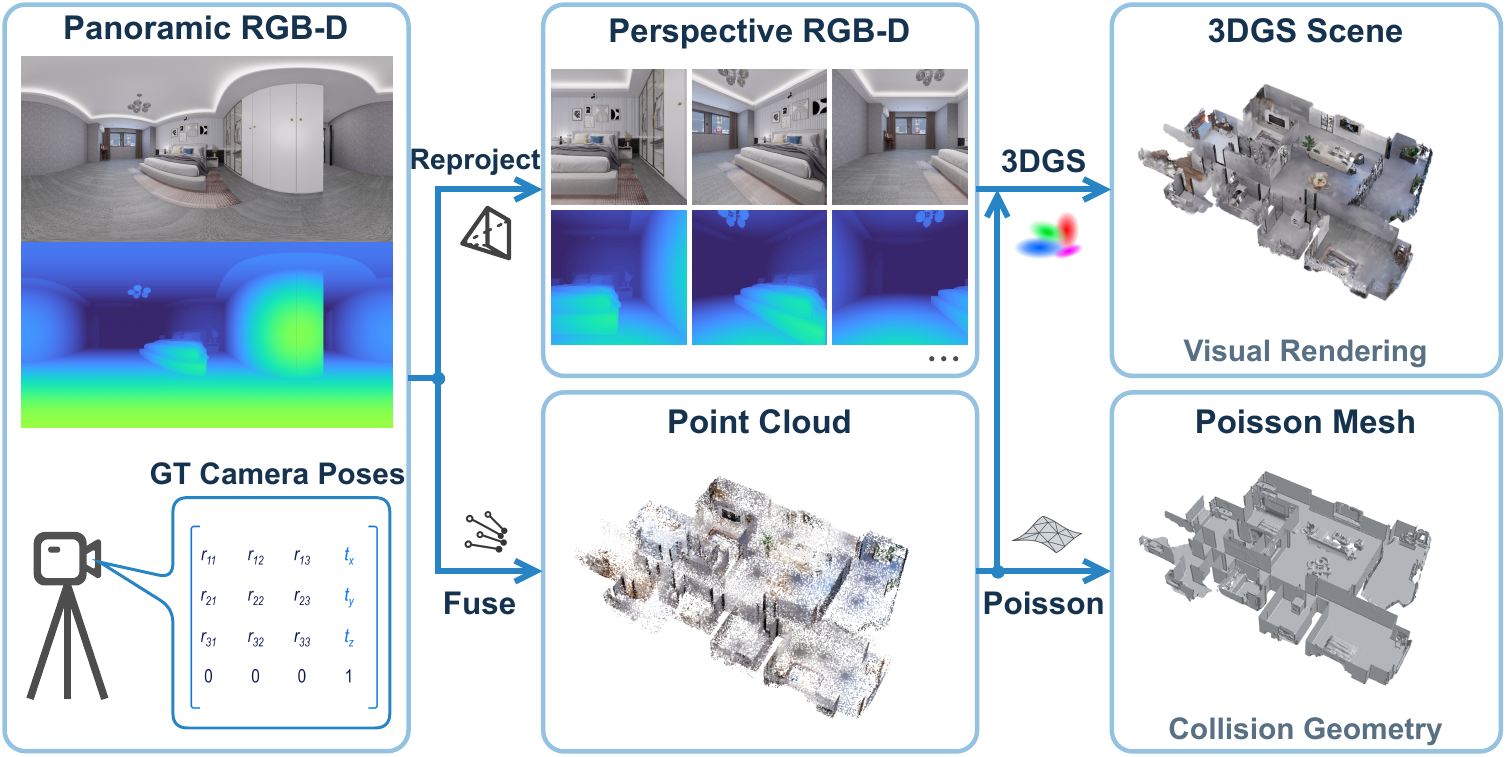}
  \caption{\textbf{Overview of the scene reconstruction pipeline.} Reprojected perspective views and fused point clouds guide the dual-branch generation of spatially aligned Gaussian visual assets and Poisson collision geometry.}
  \label{fig:reconstruction}
\end{figure}
}
\newcommand{\trajectoryfigure}{%
\begin{figure}[t]
  \centering
  \includegraphics[width=\linewidth]{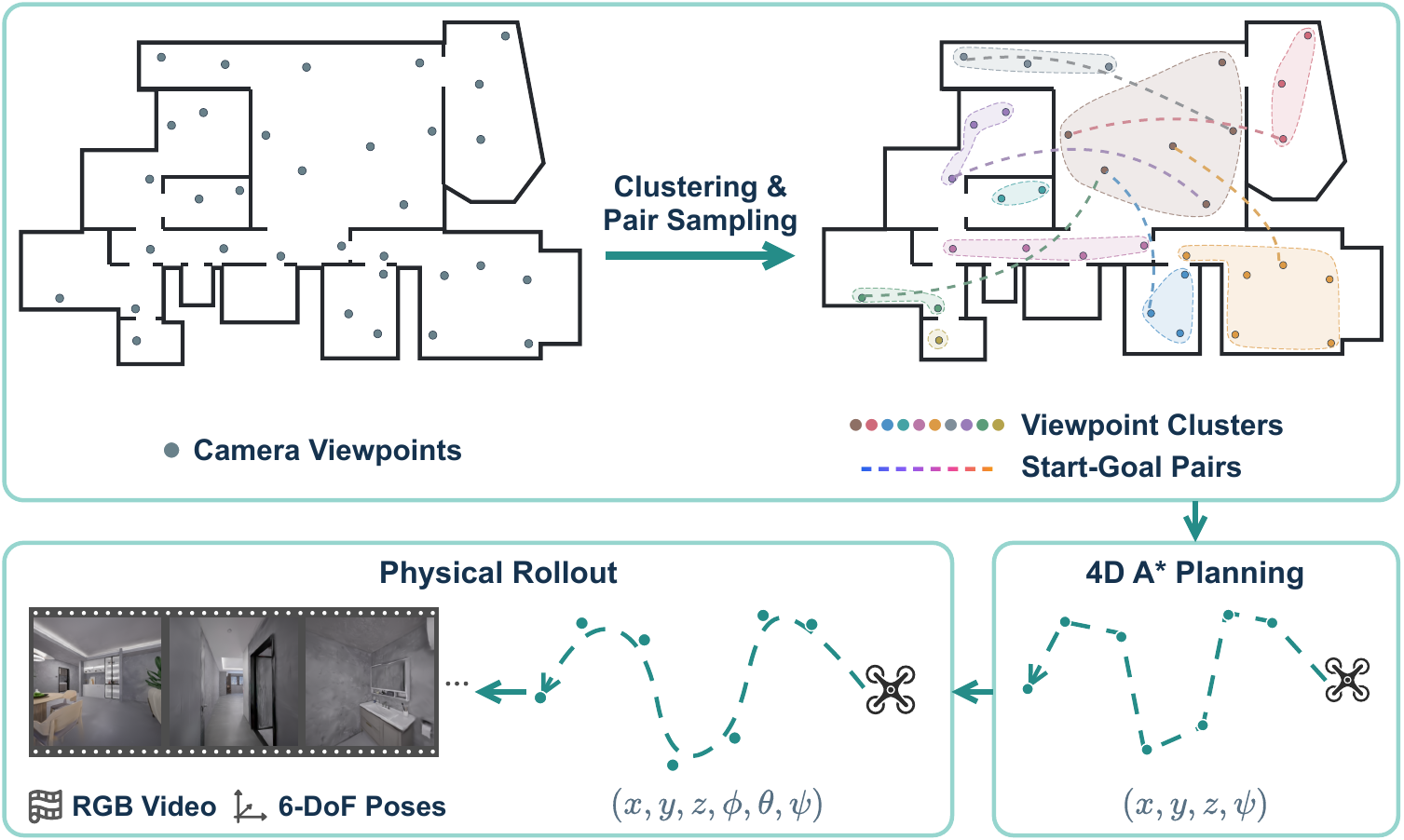}
  \caption{\textbf{Overview of the trajectory acquisition pipeline.} Cross-cluster routes planned via 4D A* are executed as physical rollouts in ProjectAirSim, outputting synchronized 10\,Hz first-person RGB video and continuous 6-DoF poses.} 
  \label{fig:trajectory}
\end{figure}
}
\newcommand{\annotationfigure}{%
\begin{figure}[t]
  \centering
  \includegraphics[width=\linewidth]{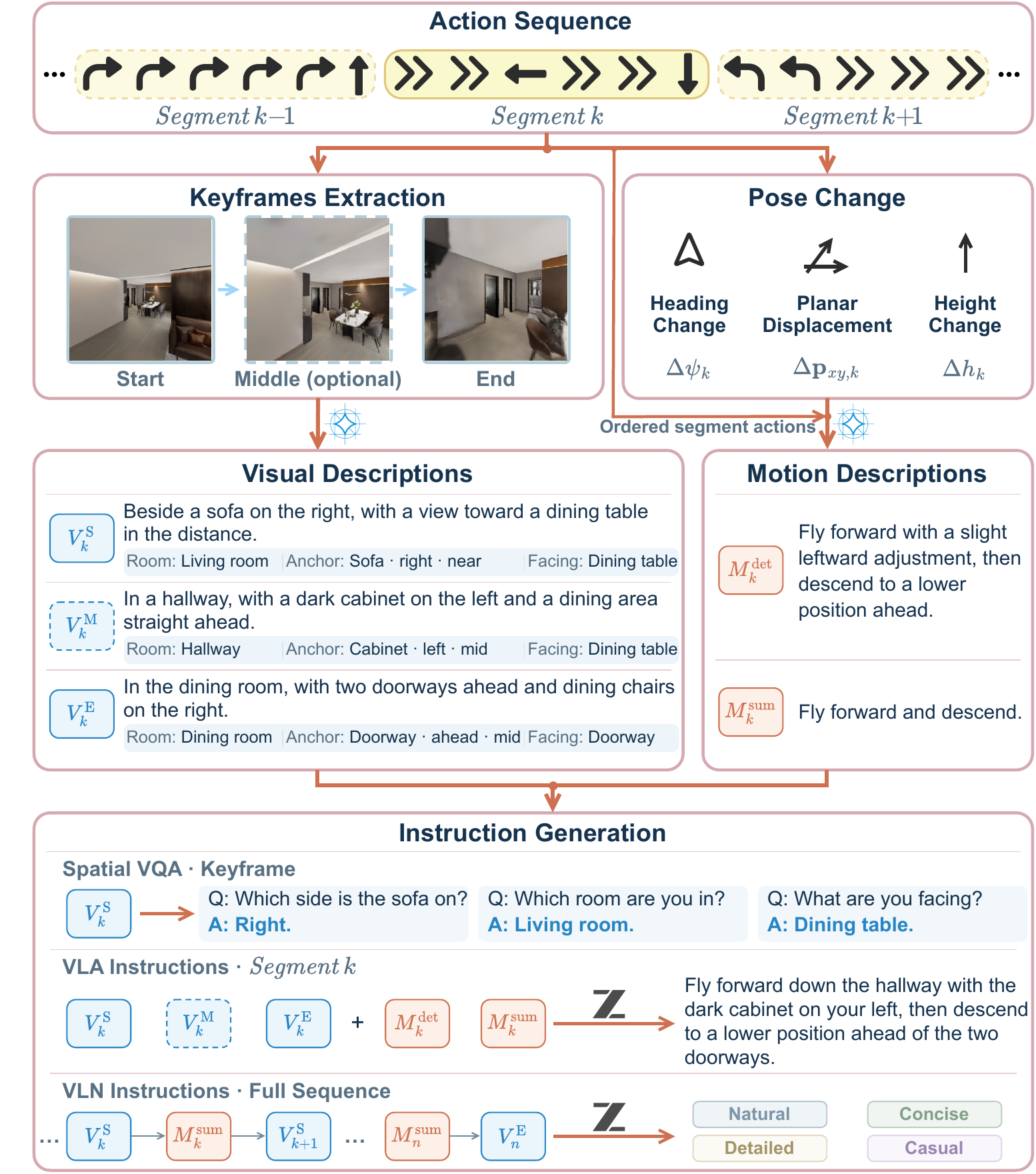}
  \caption{\textbf{Overview of the hierarchical instruction annotation pipeline.} Action-coherent segments provide decoupled keyframe visual records ($V_k^{\mathrm{S/M/E}}$) and nominal motion profiles ($M_k^{\mathrm{det/sum}}$), which are synthesized into multi-level supervisions: frame-level Spatial VQA, segment-level VLA, and multi-style route-level VLN instructions.}
  \label{fig:annotation}
\end{figure}
}
\newcommand{\datasetstatsfigure}{%
\begin{figure*}[t]
  \centering
  \includegraphics[width=\textwidth,page=1]{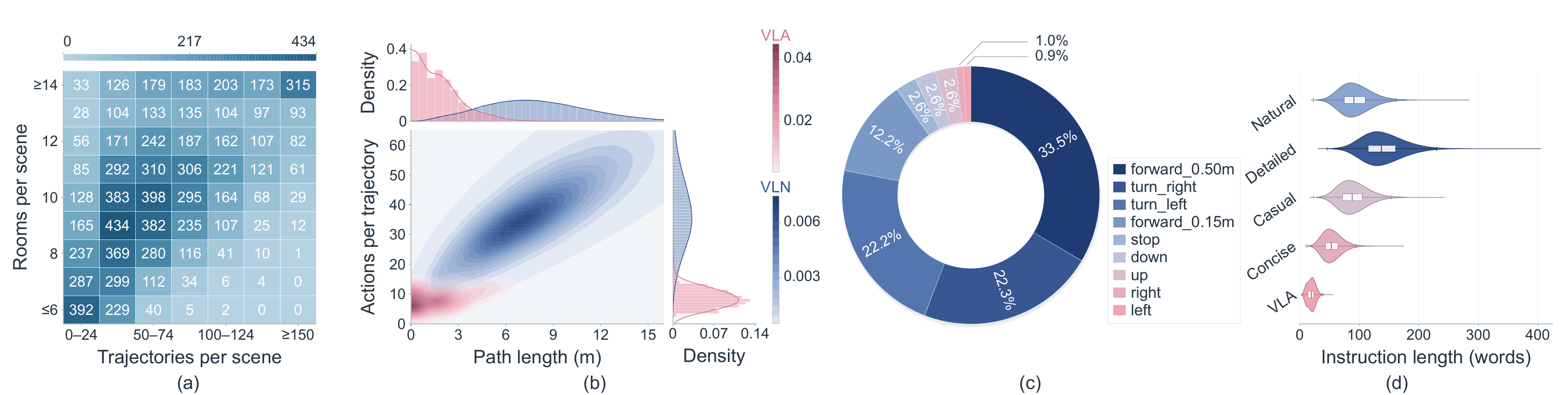}
  \caption{\textbf{Dataset statistics.} (a) Distribution of rooms or regions and trajectories across scenes. (b) Distribution of path length and action count per trajectory. (c) Action-type composition. (d) Instruction length distributions across four VLN styles and VLA.}

  \label{fig:dataset_statistics}
\end{figure*}
}
\newcommand{\benchmarktable}{%
\begin{table*}[t]
  \centering
  \caption{\textbf{Comparison between existing VLN  datasets and IndoorUAV-v2.} Above the middle dividing line lies the ground-based datasets, while below is the aerial datasets.
  $N_{\mathrm{episode}}$ and $N_{\mathrm{scenes}}$ denote the reported number of task instances (including instruction variants) and 3D scenes, respectively.
  Kinematics indicates whether continuous physical dynamics/kinematics are simulated.
  In trajectory collection and instruction generation,
  $\triangle$ denotes a mixture of manual and automatic procedures.}
\label{tab:benchmark_comparison}
  \begingroup
  \fontsize{8}{10}\selectfont
  \setlength{\tabcolsep}{2pt}
  \renewcommand{\arraystretch}{1.15}

  \begin{tabular*}{\textwidth}{
    @{\extracolsep{\fill}}lccccccc@{}
  }
    \hline

    \multirow{2}{*}{\textbf{Dataset}}
      & \multirow{2}{*}{$N_{\mathrm{episode}}$}
      & \multirow{2}{*}{$N_{\mathrm{scenes}}$}
      & \multirow{2}{*}{\textbf{Action space}}
      & \multirow{2}{*}{\textbf{Kinematics}}
      & \textbf{Auto. Traj.}
      & \textbf{Auto. Ins.}
      & \multirow{2}{*}{\textbf{Scene Environment}} \\

      & & & & &
      \textbf{Collection}
      & \textbf{Generation}
      & \\

    \hline

    R2R~\cite{r2r}
      & 21,567 & 90
      & graph-based & \xmark
      & \cmark & \xmark
      & MP3D \\

    RxR (en-US)~\cite{rxr}
      & 13,992 & 90
      & graph-based & \xmark
      & \cmark & \xmark
      & MP3D \\

    VLN-CE~\cite{vlnce}
      & 13,425 & 90
      & 2 DoF & \xmark
      & \cmark & \xmark
      & MP3D \\

    LHPR-VLN~\cite{lhprvln}
      & 3,260 & 216
      & 2 DoF & \xmark
      & \cmark & \cmark
      & HM3D \\

    SAGE-3D~\cite{sage3d}
      & 1,994,510 & 1,000
      & 2 DoF & \xmark
      & \cmark & \cmark
      & 3DGS \\

    OmniNavBench~\cite{omninavbench}
      & 7,116 & 170
      & 2 DoF & \cmark
      & \xmark & $\triangle$
      & GRScenes + MP3D \\

    \hline

    AerialVLN~\cite{aerialvln}
      & 25,338 & 25
      & 4 DoF & \xmark
      & \xmark & \xmark
      & UE4 + AirSim \\

    OpenUAV~\cite{traveluav}
      & 12,149 & 22
      & 6 DoF & \cmark
      & \xmark & \cmark
      & UE4 + AirSim \\

    UAV-Flow~\cite{uavflow}
      & 40,801 & 4
      & 6 DoF & \cmark
      & 	$\triangle$ & 	$\triangle$
      & Real + UnrealCV \\

    OpenFly~\cite{openfly}
      & 100K & 18
      & 4 DoF & \xmark
      & \cmark & \cmark
      & UE4 + AirSim, GE, \etc \\

    IndoorUAV-VLN~\cite{indooruav}
      & 16,040 & 1,075
      & 4 DoF & \xmark
      & \xmark & \cmark
      & HM3D, MP3D, \etc \\

    FlyMirage~\cite{flymirage}
      & 110K & 1,100
      & 6 DoF & \cmark
      & \cmark & \cmark
      & 3DGS \\

    \hline

    IndoorUAV-v2-VLN
      & 2,697,915 & 10,000
      & 6 DoF & \cmark
      & \cmark & \cmark
      & 3DGS \\

    IndoorUAV-v2-VLA
      & 3,078,444 & 10,000
      & 6 DoF & \cmark
      & \cmark & \cmark
      & 3DGS \\

    \hline
  \end{tabular*}

  \endgroup
  
\end{table*}%
}
\newcommand{\vlatable}{%
\begin{table*}[t]
    \centering
    \caption{Comparison results on our VLA test split.$^*$ indicates models fine-tuned on the dataset.}
    \label{tab:vla_results}
    \small
    \setlength{\tabcolsep}{4pt}
    \renewcommand{\arraystretch}{1.15}
    \begin{tabular*}{\textwidth}{@{\extracolsep{\fill}}l*{9}{c}@{}}
        \toprule
        \multirow{2}{*}{Method}
        & \multicolumn{3}{c}{Full}
        & \multicolumn{3}{c}{Easy}
        & \multicolumn{3}{c}{Hard} \\
        \cmidrule(lr){2-4}
        \cmidrule(lr){5-7}
        \cmidrule(lr){8-10}
        & SR/\%$\uparrow$ & nDTW/\%$\uparrow$ & CR/\%$\downarrow$
        & SR/\%$\uparrow$ & nDTW/\%$\uparrow$ & CR/\%$\downarrow$
        & SR/\%$\uparrow$ & nDTW/\%$\uparrow$ & CR/\%$\downarrow$ \\
        \midrule
        WorldVLN$^*$
        & 8.31 & 3.14 & 32.89
        & 10.80 & 5.07 & 26.18
        & 7.02 & 2.13 & 36.39 \\
        StreamVLN$^*$
        & 25.39 & 8.30 & \textbf{4.97}
        & 48.28 & 15.01 & \textbf{2.99}
        & 13.53 & 4.82 & \textbf{5.99} \\
        AeroVLA$^*$
        & 31.02 & 12.14 & 6.75
        & 34.23 & 13.57 & 4.54
        & 29.35 & 11.40 & 7.89 \\
        $\pi_{0.5}$$^*$
        & \textbf{53.94} & \textbf{19.49} & 7.42
        & \textbf{60.48} & \textbf{23.31} & 3.04
        & \textbf{50.56} & \textbf{17.51} & 9.70 \\
        \bottomrule
    \end{tabular*}
\end{table*}
}

\usepackage{multirow}
\usepackage{booktabs}

\newcommand{\vlntable}{%
\begin{table*}[t]
    \centering
    \caption{Comparison results on our VLN test split.$^*$ indicates models fine-tuned on the dataset.}
    \label{tab:vln_results}
    \small
    \setlength{\tabcolsep}{5pt}
    \renewcommand{\arraystretch}{1.15}
    \begin{tabular*}{\textwidth}{@{\extracolsep{\fill}}l*{9}{c}@{}}
        \toprule
        \multirow{2}{*}{Method}
        & \multicolumn{2}{c}{SR/\%$\uparrow$}
        & \multicolumn{2}{c}{OSR/\%$\uparrow$}
        & \multirow{2}{*}{RoomSR/\%$\uparrow$}
        & \multirow{2}{*}{NE/m$\downarrow$}
        & \multirow{2}{*}{nDTW/\%$\uparrow$}
        & \multirow{2}{*}{CR/\%$\downarrow$}
        & \multirow{2}{*}{CSR/\%$\downarrow$} \\
        \cmidrule(lr){2-3}
        \cmidrule(lr){4-5}
        & $\mathrm{SR}_{1.5\mathrm{m}}$ & $\mathrm{SR}_{1.0\mathrm{m}}$
        & $\mathrm{OSR}_{1.5\mathrm{m}}$ & $\mathrm{OSR}_{1.0\mathrm{m}}$
        & & & & & \\
        \midrule
        JanusVLN$^*$
        & 13.36 & 7.36
        & 16.48 & 10.61
        & 19.68 & 5.69 & 15.99
        & 76.66 & 13.96 \\
        
        Uni-NaVid$^*$
        & 22.71 & 13.36
        & 27.51 & 18.28
        & 29.86 & 4.23 & 30.91
        & 82.92 & 14.83 \\

        StreamVLN$^*$
        & 27.02 & 14.52
        & 29.79 & 17.27
        & 35.91 & 3.44 & 37.07
        & 78.71 & 13.74 \\

        GPT-6 Astra
        & 52.93 & 36.81
        & 59.28 & 45.54
        & 62.57 & 2.43
        & \textbf{51.76}
        & 72.86 & 7.52 \\

        \midrule
        \textbf{NavMaster}
        & \textbf{58.09} & \textbf{39.55}
        & \textbf{64.89} & \textbf{48.72}
        & \textbf{67.21} & \textbf{2.10} & 46.83
        & \textbf{63.81} & \textbf{5.20} \\
        \bottomrule
    \end{tabular*}
\end{table*}
}

\definecolor{cvprblue}{rgb}{0.21,0.49,0.74}
\usepackage[pagebackref,breaklinks,colorlinks,allcolors=cvprblue]{hyperref}
\def\confName{CVPR}
\def\confYear{2027}
\title{IndoorUAV-v2: Benchmarking Indoor Vision-Language UAV Navigation\\at Larger Scale and Higher Fidelity}
\author{%
  Yu Liu\textsuperscript{1,}\thanks{Equal contribution},
  Bosijin Zhang\textsuperscript{2,}\footnotemark[1],
  Hubert Lim\textsuperscript{1},
  Xu Liu\textsuperscript{1},
  Xida Liu\textsuperscript{1},
  Manni Cui\textsuperscript{2},
  Zhouhui Lian\textsuperscript{1,}\thanks{Corresponding author}\\[3pt]
  {\normalsize \textsuperscript{1}~Wangxuan Institute of Computer Technology, Peking University}\\
  {\normalsize \textsuperscript{2}~School of Electronic Information and Communications, Huazhong University of Science and Technology}\\[3pt]
{\normalsize\ttfamily
  liuyu26@stu.pku.edu.cn,
  zbsj@hust.edu.cn,
  lianzhouhui@pku.edu.cn}\\[3pt]
{\normalsize
  \textbf{Project Page:}
  \url{https://valyentinee.github.io/IndoorUAV-v2/}}
}
\usepackage{algorithm}
\usepackage{algpseudocode}

\algrenewcommand{\algorithmicrequire}{\textbf{Input:}}
\algrenewcommand{\algorithmicensure}{\textbf{Output:}}
\usepackage{pifont}
\newcommand{\cmark}{\ding{51}}
\newcommand{\xmark}{\ding{55}}
\usepackage{makecell}
\begin{document}
\maketitle
\overviewfigure
\begin{abstract}

Enabling UAVs to follow natural-language instructions and navigate safely through complex indoor environments remains a challenge.
Although IndoorUAV~\cite{indooruav} provides an initial benchmark for indoor aerial vision-language navigation (VLN), its limited scene diversity and data scale, together with the absence of collision and aerodynamic modeling, restrict realistic training and evaluation.
This paper introduces \textbf{IndoorUAV-v2}, a large-scale benchmark that combines diverse realistic indoor environments with physics-based flight simulation.
Specifically, 10,000 indoor scenes are reconstructed using 2D Gaussian Splatting and paired with metric-aligned collision geometry.
These scenes are integrated into Unreal Engine 5 to support continuous six-degree-of-freedom flight dynamics and rigid-body collision detection.
An automated data construction pipeline further generates 2.7 million long-horizon, cross-region VLN tasks and 3.1 million fine-grained vision-language-action (VLA) tasks, accompanied by hierarchical instruction annotations.
By integrating route planning with action execution, \textbf{NavMaster} is proposed as a competitive baseline that couples a high-level multimodal route planner with an action-level arbitration policy.
Extensive experiments evaluate and compare NavMaster with representative navigation methods on the proposed benchmark.
The results reveal persistent difficulties in precise instruction following and collision-free flight under continuous dynamics.
To our knowledge, IndoorUAV-v2 is the largest dataset to date for indoor vision-language UAV navigation, providing a scalable testbed with greater scene diversity and physical fidelity for training and evaluation. Our code and data will be publicly available.
\end{abstract}
\section{Introduction}
\label{sec:intro}

Vision-Language Navigation (VLN) requires embodied agents to follow natural-language instructions using visual observations.
Over recent years, research has flourished primarily across two established paradigms: indoor environments with ground-based platforms (\eg, wheeled or legged robots)~\cite{r2r,vlnce}, and outdoor environments with unmanned aerial vehicles (UAVs)~\cite{aerialvln,traveluav,openfly}.
However, UAV-based vision-language navigation within complex, cluttered, continuous 3D indoor architectures remains underexplored.
This setting introduces distinct physical and perceptual challenges: ground agents are confined to 2D planar movement without vertical 3D maneuvering, while outdoor aerial benchmarks operate in open spaces lacking the narrow passages, tight obstacle clearances, and multi-room layouts characteristic of indoor flight.

The recently introduced IndoorUAV~\cite{indooruav} benchmark established an initial testbed for indoor aerial navigation, curating over 1,000 scenes and multi-granularity tasks.
However, its reliance on manual teleoperation and trajectory augmentation limits scalable data collection.
Moreover, its simulation setup does not enforce collisions with scene geometry or model UAV flight dynamics, leaving dynamic flight behaviors, attitude variations, and collision constraints outside the data-generation and evaluation process.

To address these limitations, we present \textbf{IndoorUAV-v2}, a comprehensive framework and benchmark for physics-grounded indoor aerial VLN.
We reconstruct 10,000 diverse indoor environments from Realsee3D~\cite{argus}, establishing spatially registered 3D Gaussian Splatting (3DGS)~\cite{3dgs} visual assets and explicit collision meshes within a shared metric coordinate frame. Integrated into Unreal Engine 5 (UE5) and powered by ProjectAirSim~\cite{projectairsim}, this platform supports continuous 6-DoF multirotor flight dynamics, authentic roll-and-pitch attitude variations, and real-time rigid-body collision detection, as illustrated in Fig.~\ref{fig:overview}.

Building upon this platform, an automated pipeline samples cross-region start--goal pairs, plans reference routes using 4D A*, and executes them via closed-loop physical rollouts to acquire \textbf{691,120} continuous trajectories.
A hierarchical annotation framework decouples egocentric spatial grounding from motion intent to synthesize \textbf{2.7 million} long-horizon cross-region VLN tasks across four instruction styles, alongside \textbf{3.1 million} fine-grained local vision-language-action (VLA) tasks and auxiliary Spatial VQA data.
To complement distance-based endpoint metrics, we introduce \textbf{RoomSR}, which evaluates whether the agent terminates in the target room or spatial region.
To our knowledge, this establishes IndoorUAV-v2 as the largest dataset to date for indoor vision-language UAV flight, bridging a longstanding scale gap with unprecedented environment diversity and authentic physical dynamics.

In addition, we also propose \textbf{NavMaster}, a hierarchical baseline agent that bridges high-level semantic reasoning with local continuous action execution.
NavMaster employs a Route Planner (RP) to incrementally generate subtasks, while pairing a fine-tuned $\pi_{0.5}$~\cite{pi05} policy with an Execution Supervisor (ES) that performs pre-execution action review—accepting, replacing, or rescaling proposed motions—and determines subtask completion.
Extensive evaluations show that achieving precise instruction following while maintaining collision-free flight under continuous flight dynamics remains an open challenge.

In summary, our key contributions are fourfold:
\begin{itemize}
    \item We introduce IndoorUAV-v2, a unified and scalable framework that integrates high-fidelity simulation, automated physical data generation, and benchmark evaluation for indoor aerial VLN.
    \item We reconstruct 10k diverse indoor environments, establishing spatially registered 3DGS visual rendering and explicit collision meshes within a UE5 and ProjectAirSim platform supporting 6-DoF flight dynamics and collision detection.
    \item We construct a massive benchmark of 691,120 physically executed trajectories, 2.7M long-horizon VLN tasks, and 3.1M fine-grained VLA tasks, paired with the region-aware RoomSR metric.
    \item We systematically evaluate representative methods on IndoorUAV-v2, revealing key challenges in safe indoor flight. We further introduce NavMaster, a hierarchical baseline that combines incremental route planning with pre-execution action review and achieves state-of-the-art performance on the benchmark.
\end{itemize}

\section{Related Work}
\label{sec:related_work}

\subsection{Simulation Platform and Scene Representation}
Early VLN research predominantly relied on the Matterport3D simulator~\cite{r2r} for discrete panoramic navigation, with subsequent work extending to continuous navigation in Habitat~\cite{habitat,habitat2.0,vlnce}.
Aerial navigation benchmarks typically leverage Unreal Engine 4 with AirSim~\cite{airsim,aerialvln,traveluav}.
These platforms generally rely on pre-scanned environments or authored CAD assets, where expanding scene coverage entails substantial data acquisition costs, and visual fidelity is constrained by asset quality.
Recently, 3DGS~\cite{3dgs} has emerged as an efficient approach for photorealistic novel-view synthesis, motivating its adoption in navigation simulation and dataset synthesis~\cite{sage3d,vlaan,navgsim}.
Modern simulation ecosystems, including Isaac Sim~\cite{isaac} and Unreal Engine 5 (UE5), readily facilitate the integration of Gaussian assets.
For aerial domains, ProjectAirSim~\cite{projectairsim} natively combines UE5 environments with configurable UAV flight dynamics and control interfaces, providing a flexible framework for continuous flight execution and multi-modal sensor recording.

\subsection{Vision-Language Navigation Benchmarks}
Early indoor VLN benchmarks paired navigation trajectories with human-annotated route instructions on discrete graphs~\cite{r2r,rxr}.
Subsequent developments broadened task coverage to continuous action spaces and object-level goal grounding~\cite{vlnce,reverie,soon}, while automated pipelines further scaled up instruction--trajectory pairs~\cite{scalevln}.
Recent efforts have also advanced toward unified evaluation across diverse embodied navigation tasks~\cite{vlnverse,omninavbench}.
In aerial navigation, outdoor benchmarks investigate language-guided flight across varying altitudes and expansive environments~\cite{aerialvln,traveluav,openfly,huge}, complemented by real-world flight demonstrations paired with atomic instructions~\cite{uavflow}.
To extend aerial navigation to indoor spaces, IndoorUAV~\cite{indooruav} established the first continuous flight benchmark, providing both long-horizon VLN and fine-grained VLA tasks.
Its data pipeline combines manual teleoperation, trajectory augmentation, and automated annotation.
To enable unconstrained flight rollouts, it removes physical collision meshes from simulation scenes, focusing primarily on visual guidance.

\subsection{Vision-Language Navigation Methods}
Early VLN methods formulated navigation as sequential decision-making, using recurrent networks and cross-modal attention to process instructions and visual observations~\cite{r2r,vlnce}.
More recent approaches integrate pretrained vision-language models (VLM) into navigation policies, enabling multimodal reasoning and context aggregation from visual histories~\cite{navgpt2,navid,uninavid,streamvln}.
To enhance spatial awareness, JanusVLN~\cite{janusvln} incorporates 3D geometric priors and dual implicit memory.
Pretrained VLA models~\cite{openvla,pi0,pi05} have established an alternative paradigm for language-conditioned robotic control, with navigation applications spanning end-to-end aerial maneuvering and hierarchical flight execution~\cite{aerovla,indooruav}.
In addition, emerging research explores predictive world-action models~\cite{worldvln} that infer latent dynamics, as well as tool-use agents~\cite{agenticnav} that support zero-shot navigation via callable perceptual and memory modules.
These diverse paradigms motivate a unified benchmarking effort under realistic, continuous indoor flight conditions.
\section{IndoorUAV-v2 Benchmark}
\label{sec:benchmark}

In this section, we detail the construction pipeline of the IndoorUAV-v2 benchmark, which consists of physics-grounded scene reconstruction, automated trajectory acquisition, and hierarchical instruction annotation.

\subsection{Scene Reconstruction and Simulation Platform}
\label{sec:scene_reconstruction}

\reconstructionfigure

We source 10,000 diverse indoor environments from the Realsee3D dataset~\cite{argus}, comprising 1,000 real-world scans and 9,000 synthetic scenes, each with panoramic RGB-D observations and metric camera poses. As illustrated in Figure~\ref{fig:reconstruction}, our dual-branch pipeline converts these raw captures into spatially and physically aligned simulation environments. Specifically, while synthetic scenes offer dense ground-truth depth, real-world scans provide only sparse LiDAR measurements. To construct reliable multi-view visual and geometric representations, each panorama is reprojected into perspective observations across three pitch and eight yaw angles. For real-world scans, we employ Prior Depth Anything~\cite{priorda} on the perspective views to complete the sparse depth into dense metric maps. Multi-view depth fusion under metric camera poses then yields a dense, globally consistent point cloud per scene, serving as the foundational geometric anchor for both visual and physical asset generation.

To capture photorealistic appearance, we employ depth-supervised 2D Gaussian Splatting (2DGS)~\cite{2dgs}. Compared to vanilla 3DGS, 2DGS suppresses floating artifacts on large, textureless indoor surfaces (\eg, walls, ceilings, and floors) while achieving faster optimization and a reduced storage footprint. Simultaneously, Screened Poisson Surface Reconstruction~\cite{poisson} is applied to the fused point clouds to extract explicit collision meshes. We integrate engine-compatible Gaussian assets and physical collision meshes into UE5. Coupled with ProjectAirSim~\cite{projectairsim}, visual rendering and collision geometry share an identical metric coordinate system, enabling closed-loop continuous UAV flight with realistic physics simulation and real-time rigid-body collision checks.

\subsection{Trajectory Acquisition via Physical Execution}
\label{sec:trajectory_acquisition}

\trajectoryfigure

To acquire trajectories that faithfully reflect continuous aerodynamic flight rather than idealized kinematic paths, we establish an automated two-stage pipeline combining topological planning with physics-grounded execution (Figure~\ref{fig:trajectory}).

In the first stage, we establish navigation anchors and sample candidate pairs from the reconstructed collision geometry. Candidate viewpoints originate from panoramic camera poses in Realsee3D~\cite{argus}, whose relatively uniform indoor distribution provides natural endpoints for route planning. After filtering out viewpoints with collisions or insufficient clearance, we slice the collision mesh horizontally into 2D free-space partitions. Surviving viewpoints are then grouped via unsupervised clustering via free-space connectivity and obstacle-aware geodesic distances on these horizontal slices. To prevent degenerate wandering within confined areas, we discard intra-cluster pairs and sample start-goal pairs across distinct clusters to encourage transit between separated regions. Concurrently, spatial suppression is applied around sampled endpoints to curb redundancy while preserving pairing diversity. Between each selected pair, a 4D A* planner computes a collision-free nominal path parameterized by 4-DoF waypoints $(x, y, z, \psi)$ under strict clearance constraints.

In the second stage, rather than directly adopting nominal paths, these waypoints are dispatched to ProjectAirSim for closed-loop physical execution. A low-level flight controller drives the multirotor under continuous flight dynamics, vehicle inertia, and gravity. As the UAV maneuvers, it naturally exhibits authentic attitude variations in roll and pitch $(\phi, \theta)$ to produce accelerations—dynamics absent in discrete or kinematic simulators. We synchronously record the resulting continuous 6-DoF vehicle poses $(x, y, z, \phi, \theta, \psi)$ and render first-person RGB video observations in UE5. After acquisition, we filter out trajectories with low-quality images to ensure overall data quality.

\annotationfigure
\subsection{Hierarchical Instruction Annotation}
\label{sec:instruction_annotation}
\benchmarktable

To bridge continuous multirotor flight with language-guided navigation, our automated hierarchical annotation pipeline maps physical trajectories into multi-granularity language supervisions (Figure~\ref{fig:annotation}). Each route is partitioned into semantically coherent motion segments based on its standard action sequence—grouping dominant maneuvers while absorbing localized micro-adjustments—and mapped onto synchronized continuous physical execution trajectories. For each segment $\mathcal{S}_k$, boundary keyframes at the start and end are extracted, with an optional middle keyframe added for composite turns or extended displacements.

The pipeline decouples spatial environmental grounding from motion intent into structured records. For spatial grounding, Gemma 4 31B~\cite{gemma} extracts structured visual descriptions $V_k^{\mathrm{S}}, V_k^{\mathrm{M}}, V_k^{\mathrm{E}}$ per keyframe, recording room categories, egocentric anchor objects with relative 3D spatial relations (\eg, \texttt{Sofa $\cdot$ right $\cdot$ near}), central facing targets, and distant landmarks. For motion intent, integrating the action sequence yields nominal relative pose changes—heading $\Delta \psi_k$, planar displacement $\Delta \mathbf{p}_{xy,k}$, and altitude $\Delta h_k$ relative to the segment origin. After suppressing minor micro-motions, these nominal changes and ordered actions prompt Gemma 4 31B to generate an executive motion summary $M_k^{\mathrm{sum}}$ and a detailed maneuver description $M_k^{\mathrm{det}}$ for each segment.

These decoupled records support frame-level Spatial VQA, segment-level VLA, and route-level VLN supervision. For auxiliary Spatial VQA, single-frame fields (\eg, room categories and anchor directions) are converted directly into QA pairs without extra model calls. Next, GLM-5.3-Flash~\cite{glm5.3flash} synthesizes the remaining navigation tasks. For local VLA tasks, keyframe evidence $\{V_k^{\mathrm{S}}, V_k^{\mathrm{M}}, V_k^{\mathrm{E}}\}$ is fused with both $M_k^{\mathrm{sum}}$ and $M_k^{\mathrm{det}}$, where the summary specifies intended movements while the detailed description preserves execution order and path morphology without reintroducing pruned micro-motions. For long-horizon VLN tasks, chronological sequences of boundary visual states and summary motions (\dots $V_k^{\mathrm{S}} \to M_k^{\mathrm{sum}} \to V_{k+1}^{\mathrm{S}}$ \dots) are composed into multi-region route instructions. To maximize linguistic diversity, 	four stylistic candidates (\textit{Natural}, \textit{Concise}, \textit{Detailed}, and \textit{Casual}) expressing identical motion events under varied phrasing are generated per route; candidates with excessive lexical overlap with the Natural baseline are pruned.

\subsection{Dataset Analysis}
\label{sec:dataset_organization}

As compared in Table~\ref{tab:benchmark_comparison}, IndoorUAV-v2 scales indoor aerial navigation across 10,000 reconstructed environments. From 691,120 physically executed base trajectories, our automated pipeline synthesizes 2,697,915 long-horizon VLN tasks and 3,078,444 local VLA tasks alongside auxiliary Spatial VQA pairs, executing continuous 6-DoF dynamics in UE5 and ProjectAirSim. To standardize planning and policy interfaces, we define a discrete action space $\mathcal{A}_{\text{discrete}}$ comprising nine actions (Figure~\ref{fig:dataset_statistics}(c)). It comprises dual-step forward translations (\texttt{forward\_0.50m} and \texttt{forward\_0.15m}), in-place heading turns (\texttt{turn\_left} and \texttt{turn\_right} at $15^\circ$), vertical altitude adjustments (\texttt{up} and \texttt{down} at $0.25\,\mathrm{m}$), lateral translations (\texttt{left} and \texttt{right} at $0.25\,\mathrm{m}$), and a terminal \texttt{stop} action. 

\datasetstatsfigure

Figure~\ref{fig:dataset_statistics} highlights the structural breadth of the benchmark, exhibiting a clear functional bifurcation between short-horizon VLA control and long-horizon multi-room VLN transit across varied architectural layouts and instruction styles. To establish a rigorous evaluation protocol, we sample 8k trajectories exceeding $10\,\mathrm{m}$ to construct the VLN test split. Enforcing this length threshold eliminates trivial single-room shortcuts and demands cross-region spatial reasoning, providing high diagnostic discriminability between policies. Simultaneously, the approximately 40,000 constituent segments derived from these trajectories form the VLA test split, with zero trajectory overlap with the training corpus. We further partition VLA tasks into Easy and Hard subsets by counting distinct action types in non-boundary frames: Easy segments contain a single type, whereas Hard segments contain multiple types.

\subsection{Region-Aware Evaluation Metric: RoomSR}
\label{sec:roomsr}

Standard Success Rate (SR) relies on a rigid Euclidean distance threshold (\eg, $\le 1.5$\,m), which frequently causes false positives across thin partition walls or unduly penalizes agents stopping slightly beyond metric margins in expansive rooms. To measure goal-region attainment alongside endpoint accuracy, we introduce the \textbf{Room Success Rate (RoomSR)}. RoomSR reuses the spatial regions defined in
Section~\ref{sec:trajectory_acquisition}.
Doorway and structural boundaries separate room-scale regions,
while large open spaces are further subdivided according to
spatial distance. Let $\rho_i$ map a 3D position to its regional label in episode $i$, with out-of-boundary or collided states assigned to $\emptyset$. Given the predicted endpoint $\hat{\mathbf{p}}_i$ and ground-truth goal $\mathbf{g}_i$, RoomSR is formulated as:
\begin{equation}
\mathrm{RoomSR} = \frac{1}{N} \sum_{i=1}^{N} \mathbf{1}\!\left[ \rho_i(\hat{\mathbf{p}}_i) = \rho_i(\mathbf{g}_i) \land \rho_i(\hat{\mathbf{p}}_i) \neq \emptyset \right],
\label{eq:roomsr}
\end{equation}
where $N$ is the number of evaluated episodes, and $\mathbf{1}[\cdot]$ is the indicator function. No additional Euclidean distance threshold is imposed within the target room or spatial region. By assessing whether the agent terminates in the target spatial region, RoomSR complements distance-based SR with region-level goal attainment.

\section{NavMaster}
\label{sec:navmaster}

We introduce NavMaster, a hierarchical agent for indoor aerial VLN that combines multimodal task planning, a fine-tuned flight policy, and action review during execution.

\subsection{Task Definition}
\label{sec:navmaster_task}

An indoor aerial navigation episode is specified by a natural-language instruction $\mathcal{I}$ and an initial UAV pose
$\mathbf{q}_0=(x_0,y_0,z_0,\phi_0,\theta_0,\psi_0)$,
where the components represent position, roll, pitch, and yaw.
At each decision step $t$, the agent receives an RGB observation $o_t$ and selects a motion command $a_t$.
Executing these commands in the simulator produces a trajectory
$\tau=(\mathbf{q}_0,\ldots,\mathbf{q}_T)$.
The objective is to follow the instruction, reach the specified destination, and determine when to terminate, while avoiding collisions.

We consider two complementary settings.
In local VLA tasks, an instruction specifies a short, coherent flight segment that may combine translation, rotation, and altitude changes.
In long-horizon VLN tasks, an instruction describes a complete route involving multiple spatial transitions and navigation goals.
NavMaster addresses the latter setting by generating successive subtasks and using a local VLA policy to execute them.

\subsection{Method Description}
\label{sec:navmaster_architecture}

NavMaster comprises a global planning system and an action execution system, operating at the route and action levels, respectively.
Specifically, the global planning system employs a general-purpose multimodal agent as a \textbf{Route Planner (RP)} to interpret the complete instruction and generate successive subtasks.
At the action level, the execution system pairs a fine-tuned $\pi_{0.5}$ policy with an \textbf{Execution Supervisor (ES)}, a multimodal agent that reviews proposed actions, intervenes when necessary, and determines subtask completion.

At initialization, RP receives the full instruction $\mathcal{I}$ and the first observation $o_0$, and produces the first subtask:
\begin{equation}
s_1=\mathcal{P}_{\mathrm{RP}}(\mathcal{I},o_0).
\end{equation}
Each subtask expresses a local navigation objective that the execution system can pursue.
Subtasks are generated incrementally, allowing subsequent planning decisions to incorporate observations collected during execution.

The local policy is fine-tuned on the VLA training episodes of IndoorUAV-v2.
For an active subtask $s_k$, it uses the current observation to produce a motion proposal $\hat{a}_t$.
Before this proposal is executed, ES receives $s_k$, $o_t$, and $\hat{a}_t$, and selects one of four decisions: \emph{accept}, \emph{reject}, \emph{rescale}, or \emph{stop}.

An accepted proposal is executed directly.
If ES rejects the proposal, it outputs a standardized discrete flight primitive, which is converted into an executable command $a_t^{\mathrm{std}}$.
The rescale decision adjusts the proposed motion magnitudes while preserving their directions.
For these three decisions, the executed command is
\begin{equation}
a_t=
\begin{cases}
\hat{a}_t,
& d_t=\mathrm{accept},\\
a_t^{\mathrm{std}},
& d_t=\mathrm{reject},\\
\operatorname{Rescale}(\hat{a}_t,\eta_t),
& d_t=\mathrm{rescale},
\end{cases}
\label{eq:navmaster_action_review}
\end{equation}
where $d_t$ is the review decision and $\eta_t$ denotes the magnitude-adjustment parameters supplied by ES.
After execution, the simulator returns a new observation $o_{t+1}$, which is added to the current subtask's observation history $\mathcal{H}$.
The policy and reviewer then repeat this process using the updated view.

When ES judges that the active subtask is complete, it issues a local STOP signal and returns control to RP.
A temporally subsampled sequence of observations from the completed subtask is provided to RP together with the full instruction.
RP assesses the observed progress and either generates the next subtask or confirms completion of the entire route.
If a new subtask is issued, execution resumes from the latest observation.
The episode terminates only after ES issues a subtask STOP and RP confirms that the complete instruction has been fulfilled. The complete inference workflow is formalized in Algorithm~\ref{alg:navmaster}.

\section{Experiments}
\label{sec:experiments}

\subsection{Evaluation Metrics}
\label{sec:evaluation_metrics}

We evaluate navigation performance across task completion, trajectory fidelity, and flight safety.
Specifically, VLA is evaluated using Success Rate (\textbf{SR}), normalized Dynamic Time Warping (\textbf{nDTW}), and Collision Rate (\textbf{CR}).
For long-horizon VLN, we additionally report Oracle Success Rate (\textbf{OSR}), Navigation Error (\textbf{NE}), Room Success Rate (\textbf{RoomSR}), and Collision Step Ratio (\textbf{CSR}).
For task completion, VLA success requires a final position error below $0.5\,\mathrm{m}$ and a wrapped yaw error below $\pi/4$, while VLN SR and OSR are evaluated at distance thresholds of $1.5\,\mathrm{m}$ and $1.0\,\mathrm{m}$ (with OSR checking whether any visited pose reaches the goal).
NE measures the mean 3D endpoint distance to the target, and RoomSR (Eq.~\eqref{eq:roomsr}) explicitly quantifies target-region arrival.
For trajectory fidelity, nDTW~\cite{ndtw} assesses 3D positional path alignment for VLN and joint position-yaw alignment for VLA~\cite{indooruav}.
Finally, flight safety is captured by CR (the percentage of episodes containing at least one collision) and CSR (the average fraction of colliding steps per episode across all test cases).

\begin{algorithm}[t]
\caption{NavMaster Inference}
\label{alg:navmaster}
\begin{algorithmic}[1]
\Require Instruction $\mathcal{I}$, initial observation $o_0$,
         pose $\mathbf{q}_0$, environment $\mathrm{Env}$
\Require RP $\mathcal{P}_{\mathrm{RP}}$,
         ES $\mathcal{E}_{\mathrm{ES}}$,
         fine-tuned policy $\pi_{0.5}$
\Ensure Executed trajectory $\tau$

\State $o \gets o_0,\;
        \mathcal{H} \gets [o_0],\;
        \tau \gets [\mathbf{q}_0]$
\State $s \gets \mathcal{P}_{\mathrm{RP}}(\mathcal{I},o)$

\While{$s \neq \mathrm{DONE}$}
    \State $\hat{a} \gets \pi_{0.5}(s,o)$
        \Comment{Propose an action}
    \State $(d,a^{\mathrm{std}},\eta) \gets
        \mathcal{E}_{\mathrm{ES}}(s,o,\hat{a})$

    \If{$d = \mathrm{stop}$}
        \State $\widetilde{\mathcal{H}} \gets
            \operatorname{Subsample}(\mathcal{H})$
        \State $s \gets \mathcal{P}_{\mathrm{RP}}
            (\mathcal{I},\widetilde{\mathcal{H}},o)$
        \State $\mathcal{H} \gets [o]$
            \Comment{Reset subtask history}
    \Else
        \If{$d = \mathrm{accept}$}
            \State $a \gets \hat{a}$
                \Comment{Use the policy proposal}
        \ElsIf{$d = \mathrm{reject}$}
            \State $a \gets a^{\mathrm{std}}$
                \Comment{Use the replacement command}
        \ElsIf{$d = \mathrm{rescale}$}
            \State $a \gets
                \operatorname{Rescale}(\hat{a},\eta)$
        \EndIf

        \State $(o,\Delta\tau) \gets
            \mathrm{Env}.\mathrm{step}(a)$
        \State $\tau \gets
            \tau \mathbin{\Vert}\Delta\tau$
        \State $\mathcal{H} \gets
            \mathcal{H}\mathbin{\Vert}[o]$
    \EndIf
\EndWhile

\State \Return $\tau$
\end{algorithmic}
\end{algorithm}

\subsection{Baseline Models}
\label{sec:baselines}
\vlatable

\vlntable
We evaluate representative baselines across four distinct paradigms on IndoorUAV-v2: learned VLA control, predictive world-action modeling, history-conditioned VLN, and general-purpose multimodal reasoning.

For fine-grained VLA tasks, we evaluate continuous policies AeroVLA~\cite{aerovla} and $\pi_{0.5}$~\cite{pi05}, alongside the predictive world model WorldVLN~\cite{worldvln}.
Conditioned on the instruction $\mathcal{I}$, visual observation $o_t$, and auxiliary flight states $c_t$, these models predict continuous motion commands:
\begin{equation}
\hat{A}_t = \mathcal{F}_{\mathrm{VLA}}(\mathcal{I}, o_t, c_t),
\end{equation}
where $\hat{A}_t = (\hat{a}_t, \ldots, \hat{a}_{t+h-1})$ represents the predicted continuous action sequence over execution horizon $h$.
Additionally, to investigate how standardized discrete primitives perform on fine-grained flight control, we fine-tune StreamVLN~\cite{streamvln} on our VLA split as a discrete-action baseline.

For long-horizon VLN tasks, we benchmark Uni-NaVid~\cite{uninavid}, StreamVLN~\cite{streamvln}, and JanusVLN~\cite{janusvln}.
These models predict sequential navigation decisions mapped into discrete flight primitives:
\begin{equation}
a_t = \mathcal{F}_{\mathrm{VLN}}(\mathcal{I}, \mathcal{H}_{t}, o_t),
\end{equation}
where $\mathcal{H}_t$ denotes the model-specific visual observation history constructed up to step ${t-1}$, and $a_t \in \mathcal{A}_{\text{discrete}}$ represents the predicted discrete command defined in Section~\ref{sec:dataset_organization}.

Finally, we evaluate GPT-6 Astra~\cite{astra}, a general-purpose multimodal model, to benchmark zero-shot embodied reasoning against domain-specialized navigation policies.

\subsection{Implementation Details}
\label{sec:implementation_details}

For fair evaluation across learned baselines, $\pi_{0.5}$, AeroVLA, StreamVLN, Uni-NaVid, and JanusVLN are fine-tuned via LoRA~\cite{lora} using an identical, randomly sampled subset of 250,000 trajectories and their paired VLN/VLA instances from the training corpus. In contrast, for WorldVLN, we keep its world model backbone frozen and exclusively fine-tune its action decoding head for command alignment. All policy training is conducted across two compute nodes: one with $4 \times \text{NVIDIA A100 (80GB)}$ and another with $8 \times \text{RTX 4090 (48GB)}$ GPUs. For zero-shot multimodal evaluations, GPT-6 Astra operates under its maximum reasoning budget (\textit{max}). In NavMaster, we employ GPT-6 Astra (\textit{max}) as the Route Planner and GPT-6.1 Sol (\textit{medium}) as the Execution Supervisor to balance high-level planning fidelity with verification efficiency.
\subsection{Quantitative Results}
\label{sec:quantitative_results}

\paragraph{VLA Evaluation.}
As summarized in Table~\ref{tab:vla_results}, collision rates on VLA tasks remain modest and mostly stay below 10\%, primarily because trajectories are substantially shorter than in VLN.
Among all baselines, fine-tuned $\pi_{0.5}$ achieves the best overall performance, attaining 53.94\% SR and 19.49\% nDTW on the Full split while maintaining over 50\% SR on Hard tasks.
AeroVLA demonstrates consistent baseline capability with 31.02\% SR.
Although StreamVLN yields the lowest collision rate at 4.97\%, this conservatism stems from premature stop predictions, which cause its success rate to drop sharply from 48.28\% on Easy tasks to 13.53\% on Hard tasks.
Finally, WorldVLN performs poorly across all metrics, achieving only 8.31\% SR.
Tuning only its action head while keeping the backbone frozen fails to transfer across 10k diverse indoor layouts, demonstrating the non-trivial challenge of our physical benchmark.

\paragraph{VLN Evaluation.}
Table~\ref{tab:vln_results} reports the long-horizon VLN results.
Across all evaluated models, collision rates exceed 63\% and CSR stays above 5\%, confirming that collision-free indoor flight under continuous dynamics remains an open challenge.
Comparing model paradigms, the general-purpose GPT-6 Astra substantially outperforms all fine-tuned domain-specific VLMs, nearly doubling the success rate of StreamVLN from 27.02\% to 52.93\% and improving RoomSR to 62.57\%.
This demonstrates the superior zero-shot spatial reasoning and instruction grounding of frontier multimodal models.

NavMaster achieves the state-of-the-art performance across both task completion and flight safety, securing 58.09\% $\mathrm{SR}_{1.5\mathrm{m}}$, 67.21\% RoomSR, 2.10\,m NE, and the lowest collision metrics with 63.81\% CR and 5.20\% CSR.
NavMaster's lower nDTW may partly reflect denser action-endpoint sampling from its smaller motion increments.
Crucially, behavioral profiling of ES reveals that approximately 63\% of $\pi_{0.5}$ proposals are accepted directly, 32\% are rejected and replaced with safe primitives, and only 5\% are rescaled.
This distribution confirms that $\pi_{0.5}$ serves as the primary continuous locomotion engine, while ES selectively intervenes to enforce physical safety and verify subtasks.
Qualitative flight rollouts, dynamic video demonstrations, and failure case analyses are provided in the supplementary material and accompanying video.

\section{Conclusion}
\label{sec:conclusion}

We presented \textbf{IndoorUAV-v2}, a large-scale, physics-grounded benchmark for indoor aerial VLN.
Across 10k reconstructed scenes, our platform couples 3DGS with explicit collision meshes in UE5 and ProjectAirSim, enabling continuous 6-DoF flight dynamics and real-time collisions.
An automated pipeline executes physical trajectories to synthesize millions of multi-granularity VLN and VLA tasks, evaluated alongside the region-aware RoomSR metric.
Benchmarking diverse baselines and our hierarchical NavMaster agent demonstrates that safe, collision-free flight under continuous flight dynamics remains challenging.
NavMaster leads the evaluated VLN baselines in success and collision metrics, motivating further research on coordinating high-level planning and local control.
Beyond language-guided flight, our simulation ecosystem and automated pipeline provide versatile assets that may support broader embodied tasks (\eg, object navigation and active exploration), establishing a scalable foundation for safe aerial autonomy.
\typeout{PILOTNAV_MAIN_PAGES=\number\numexpr\value{page}-1\relax}
{\small
\bibliographystyle{ieeenat_fullname}
\bibliography{reference}
}
\clearpage

\appendix
\setcounter{page}{1}
\renewcommand{\thepage}{S\arabic{page}}
\maketitlesupplementary

\section{NavMaster Component Ablations}
\label{sec:navmaster_ablation}

We compare NavMaster against three ablated variants. \textbf{w/ Sol ctrl.} retains the Route Planner (RP) and replaces $\pi_{0.5}$ and the Execution Supervisor (ES) with GPT-6.1 Sol, which directly predicts standardized discrete flight actions. \textbf{w/o ES} retains the RP and executes the continuous waypoints predicted by $\pi_{0.5}$ without action review. \textbf{w/ static plan} preserves the same execution system while replacing the online RP with a fixed subtask sequence prepared before flight; for this lightweight text-only step, we prompt GPT-6 Luna to segment each VLN instruction and rewrite each segment as a subtask instruction in the style demonstrated by the VLA examples, while preserving the original directive order.

\begin{table}[t]
  \centering
  \small
  \setlength{\tabcolsep}{2pt}
  \caption{NavMaster component ablations on VLN.
  NE is reported in meters and all other metrics in percentages.}
  \label{tab:navmaster_ablation}
  \begin{tabular}{@{}lcccccc@{}}
    \toprule
    Method & $\mathrm{SR}_{1.5\mathrm{m}}\!\uparrow$
    & RoomSR$\uparrow$ & NE$\downarrow$ & nDTW$\uparrow$
    & CR$\downarrow$ & CSR$\downarrow$ \\
    \midrule
    NavMaster      & 58.09 & \textbf{67.21} & \textbf{2.10}
                   & 46.83 & 63.81 & \textbf{5.20} \\
    w/ Sol ctrl.   & \textbf{61.44} & 66.80 & 2.14
                   & \textbf{48.93} & 79.49 & 8.92 \\
    w/o ES         & 31.86 & 37.38 & 3.72 & 28.75 & 75.00 & 5.69 \\
    w/ static plan & 11.74 & 21.79 & 5.39 & 26.33
                   & \textbf{58.22} & 5.38 \\
    \bottomrule
  \end{tabular}
\end{table}

\paragraph{Supervised continuous control vs.\ direct GPT-6.1 Sol control.}
Table~\ref{tab:navmaster_ablation} shows that NavMaster and w/ Sol ctrl.\ achieve comparable navigation accuracy, with each leading on two of the four navigation metrics. However, NavMaster lowers CR and CSR by 15.68 and 3.72 percentage points, respectively, reducing both the proportion of episodes with collisions and the per-step collision rate. Notably, all three variants using $\pi_{0.5}$ for continuous waypoint prediction share this low-CSR advantage (5.20\%--5.69\% vs.\ 8.92\%), and the two configurations that additionally retain Sol-based execution review achieve the lowest CR and CSR overall, supporting the synergy between continuous waypoint prediction and action review.

\paragraph{Effect of the Execution Supervisor.}
Removing ES (\textbf{w/o ES}) isolates the contribution of action review. Although the continuous policy alone still attains a lower CSR than direct Sol control (5.69\% vs.\ 8.92\%), episode-level collisions increase substantially relative to full NavMaster (CR: 75.00\% vs.\ 63.81\%), accompanied by sharp drops in both goal attainment and trajectory fidelity. Even so, w/o ES still surpasses the reported StreamVLN scores on SR and RoomSR (Table~\ref{tab:vln_results} of the main paper), indicating that the retained online RP can effectively steer the drone toward the goal even when $\pi_{0.5}$ proposals are executed directly.

\begin{figure}[t]
    \centering
    \includegraphics[width=0.95\linewidth]{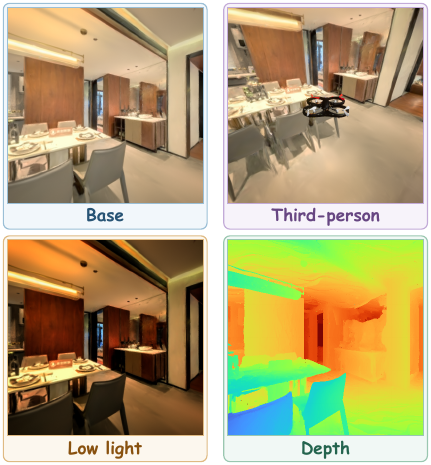}
    \caption{\textbf{Example camera viewpoints and rendering outputs.} The UE5 simulator provides the default $400\times400$ ($90^\circ$ FOV) first-person RGB (\textit{Base}), third-person UAV view (\textit{Third-person}), and low-light RGB (\textit{Low light}), while \texttt{SIBR Viewer} renders the aligned depth map (\textit{Depth}).}
    \label{fig:camera}
\end{figure}

\paragraph{Importance of online replanning.}
The w/ static plan variant provides a complementary contrast. Retaining supervised waypoint execution yields the lowest CR (58.22\%) and a low CSR (5.38\%), yet replacing the online RP with a pre-flight plan causes the variant to rank last across all four navigation metrics. This gap confirms that conditioning subsequent subtasks on visual observations from completed subtasks is essential for adapting the route as execution unfolds.

\begin{figure*}[t]
    \centering
    \includegraphics[width=\textwidth]{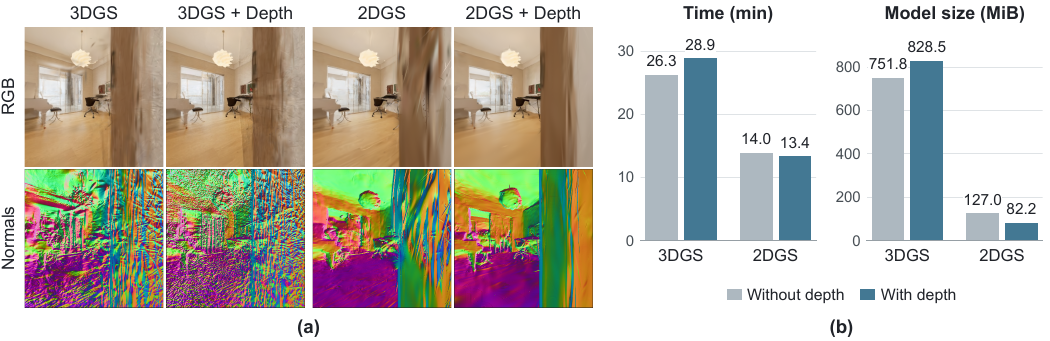}
    \caption{\textbf{Indoor scene reconstruction with and without depth
    supervision.} (a) RGB renderings and depth-derived surface normals
    at a shared novel viewpoint. (b) Mean wall-clock reconstruction
    time and final PLY file size across 30 scenes. Each reconstruction
    ran for 30,000 iterations.}
    \label{fig:scene_reconstruction}
\end{figure*}
\section{Scene Reconstruction}
\label{sec:appendix_scene_reconstruction}

We selected 30 indoor scenes from IndoorUAV-v2 and reconstructed each
using 3DGS and 2DGS, both with and without depth supervision. For each
scene, all four configurations used the same RGB views and initial
point cloud. We compare novel-view appearance and surface geometry
qualitatively and assess the time and storage required to reconstruct
each scene.

In Fig.~\ref{fig:scene_reconstruction}(a), the other configurations
show pronounced warping around the foreground doorframe, along with
streaks and abrupt changes in the surface normals. Depth-supervised
2DGS better preserves the shape of the doorframe and produces more
consistent normals on the adjacent wall. Its shorter reconstruction
time and smaller model files also reduce the compute and storage
required to build the benchmark at scale. These advantages motivate
our use of depth-supervised 2DGS for the visual assets in IndoorUAV-v2.

\section{Simulation Platform}
\label{sec:simulation_platform}

\subsection{Scene Integration and Collision Configuration}
To render reconstructed environments in UE5, we first convert each 2DGS
scene into a 3DGS representation and import it as a UE5 asset using the
\texttt{NanoGS} plugin.
Each rendered scene is paired with a static collision mesh that remains
hidden from rendered views.
Collision detection is enabled only for the quadrotor's convex body
collider, which has a horizontal diagonal of $0.30\,\mathrm{m}$.
We set the restitution and friction coefficients to $0$ and $0.5$,
respectively.

\begin{figure*}[t]
    \centering
    \includegraphics[width=\textwidth]{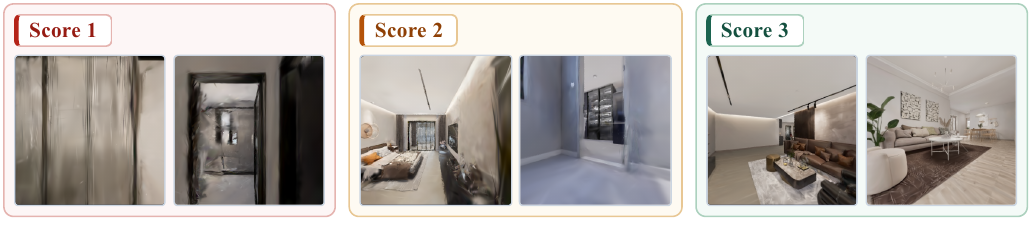}
    \caption{\textbf{Representative keyframes rated by Gemma~4~31B across the three point visual quality scale.} \textit{Score~1}: severe reconstruction artifacts obscuring scene content; \textit{Score~2}: visible local artifacts with a recognizable layout; \textit{Score~3}: clear views with no obvious defects.}
    \label{fig:quality_scoring}
\end{figure*}

\subsection{Flight Dynamics and Control Limits}
We use ProjectAirSim's \texttt{FastPhysics} backend and SimpleFlight
controller with a $5\,\mathrm{ms}$ simulation time step.
The X-configuration quadrotor consists of a $0.20\,\mathrm{kg}$ airframe
and four $12.5\,\mathrm{g}$ rotor assemblies, for a total mass of
$0.25\,\mathrm{kg}$. The propellers are $80\,\mathrm{mm}$ in diameter,
with a maximum speed of $27{,}000\,\mathrm{rpm}$ and a motor response
time constant of $20\,\mathrm{ms}$.

We convert nominal waypoints into horizontal velocity, altitude, and
yaw-rate commands at $0.1\,\mathrm{s}$ intervals using
acceleration-limited triangular or trapezoidal velocity profiles.
Forward, lateral, and vertical speeds are capped at $2.7$, $1.0$, and
$0.5\,\mathrm{m/s}$, respectively, with an overall speed limit of
$2.9\,\mathrm{m/s}$. Translational acceleration is limited to
$11\,\mathrm{m/s^2}$, while yaw rate and yaw acceleration are bounded
at $100^\circ/\mathrm{s}$ and $320^\circ/\mathrm{s^2}$, respectively.
For post-collision retries, we scale these limits to $70\%$ of their
base values while keeping the collision configuration unchanged.

\subsection{Rollout Recording and Rendering}
During trajectory collection, we log vehicle poses at
$10\,\mathrm{Hz}$ and terminate each rollout upon its first collision.
In a separate replay pass, UE5 renders one $400\times400$ first-person
RGB image ($90^\circ$ field of view) per recorded pose and pairs each
image with its pose by frame index.

In addition, the simulator provides both first-person and third-person
views of UAV flight, and configurable camera settings enable RGB capture
under different lighting conditions. We also use \texttt{SIBR Viewer} to
render depth maps, surface normal maps, and other auxiliary outputs, as
illustrated in Figure~\ref{fig:camera}.

\section{Dataset Construction and Annotation}
\subsection{Trajectory Filtering and Data Cleaning}

Before instruction annotation, we segmented the trajectories
collected along A* routes and extracted keyframes using the same
procedure as in the annotation pipeline. Gemma 4 31B rated the
visual quality of each keyframe on a three-point scale. A score
of 1 indicated severe reconstruction artifacts that obscured
scene content, 2 indicated visible artifacts, and 3 indicated
a clear view with no obvious reconstruction defects. Figure~\ref{fig:quality_scoring} shows representative keyframes
at each visual quality score.

For a trajectory with $K$ keyframes and scores $s_1,\ldots,s_K$,
we excluded the first keyframe and applied the following visual
quality criterion:
\begin{equation}
    \frac{1}{K-1}\sum_{k=2}^{K}\mathbf{1}[s_k=1] \leq 0.15.
\end{equation}
Among the trajectories that passed this criterion, we retained only
those with no collisions during simulator execution. Together, the
two filters reduced the approximately 1.5 million candidate
trajectories to 691k for instruction annotation.

\subsection{Annotation Prompts and Generation Settings}
\begin{figure*}[t]
    \centering
    \includegraphics[width=\textwidth]{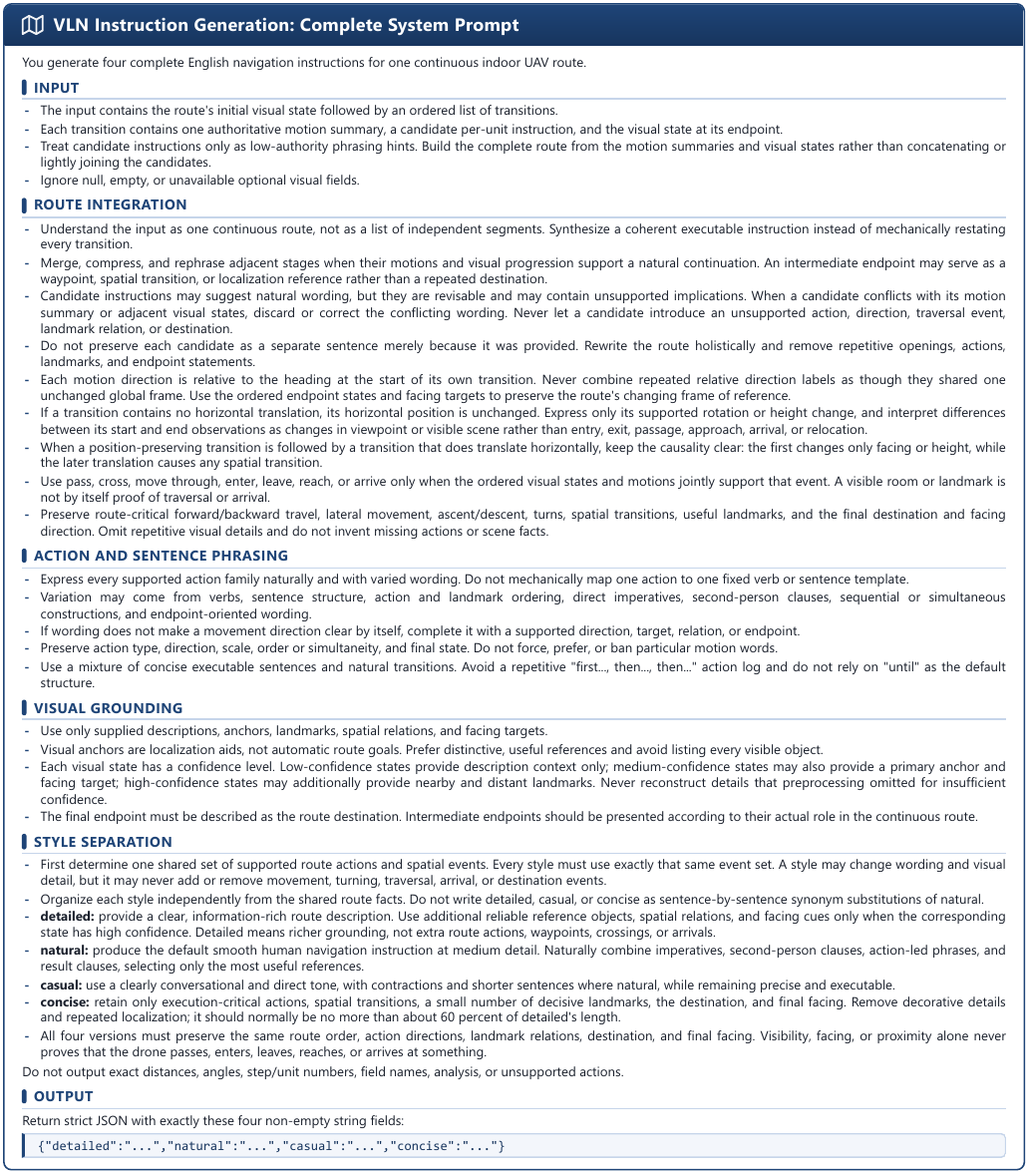}
    \caption{System prompt for VLN instruction generation.}
    \label{fig:vln_annotation_prompt}
\end{figure*}

\begin{figure*}[t]
    \centering
    \includegraphics[width=\textwidth]{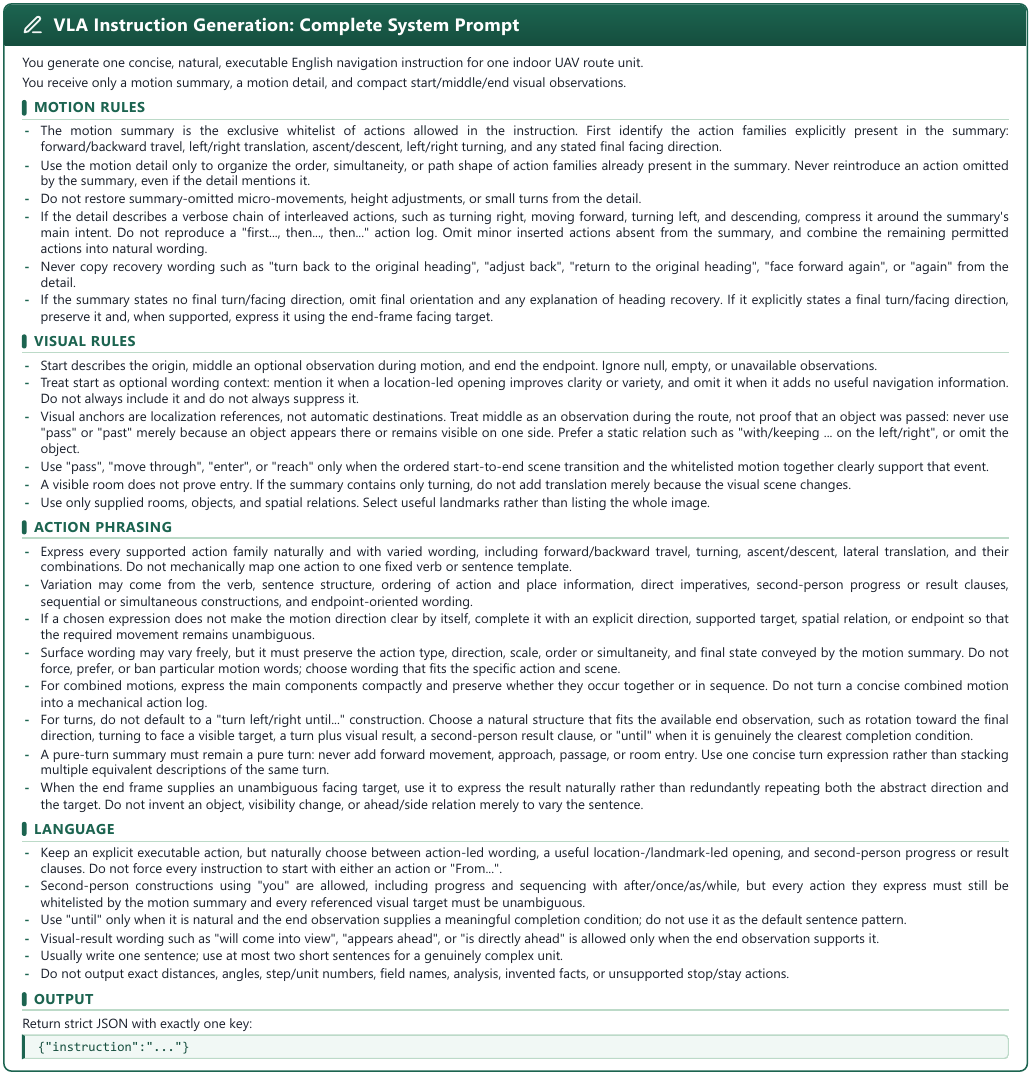}
    \caption{System prompt for VLA instruction generation.}
    \label{fig:vla_annotation_prompt}
\end{figure*}

Figures~\ref{fig:vln_annotation_prompt} and \ref{fig:vla_annotation_prompt} show the prompts used to generate
segment-level VLA and route-level VLN instructions, respectively.
The VLN generator receives the corresponding VLA instructions as
optional phrasing cues and grounds the route description in the
ordered motion summaries and visual observations.

\subsection{A Complete Trajectory Annotation Example}

\begin{figure*}
    \centering
    \includegraphics[
        width=0.95\textwidth,
        keepaspectratio
    ]{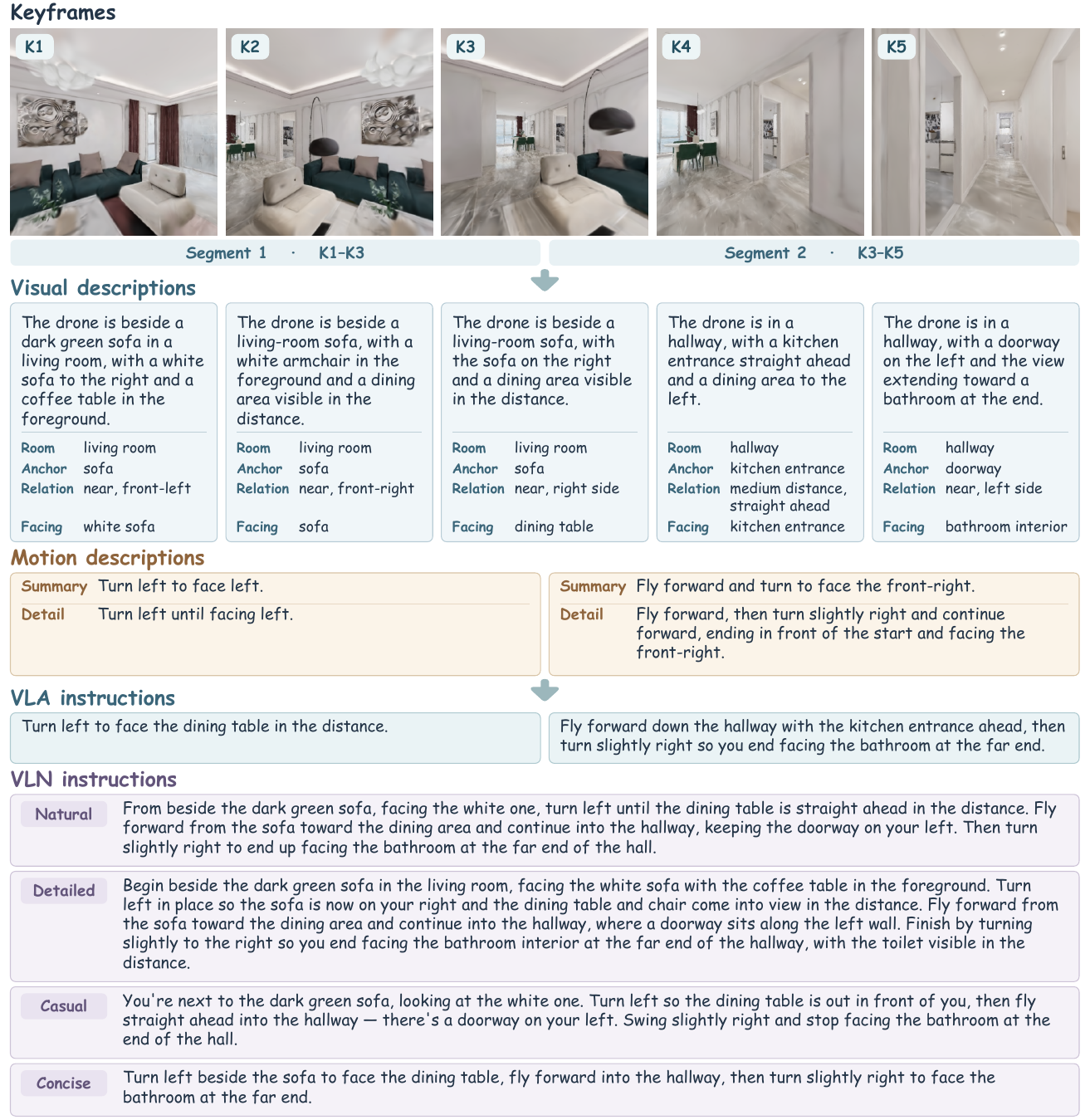}
    \caption{\textbf{A complete trajectory annotation example.}
    K1--K5 denote successive keyframes, with K3 shared by both
    segments.}
    \label{fig:trajectory_annotation_example}
\end{figure*}

Figure~\ref{fig:trajectory_annotation_example} follows a UAV from a
living-room sofa into a hallway. During the first segment (K1--K3),
the UAV turns left to face the dining table. During the second
(K3--K5), it flies forward and turns slightly right to face the
bathroom at the far end of the hallway. At the shared keyframe K3,
the recorded facing target is the dining table, which also appears
in the first segment's VLA instruction.

\subsection{Annotation Cost}
Data cleaning and annotation were performed via OpenRouter at a total API cost of approximately US\$7,150. Gemma 4 31B was used for trajectory cleaning and visual and motion description generation, costing approximately US\$3,200 over seven weeks. GLM-5.3-Flash generated VLA and VLN instructions, costing approximately US\$3,950 over five weeks.

\section{Evaluation Protocol}
\subsection{Evaluation Settings}

\paragraph{VLN.}
We evaluated each fine-tuned VLN baseline on all 8k test
trajectories. For each trajectory, we randomly selected one
instruction and kept it fixed across methods. To limit token
costs and evaluation time, we evaluated GPT-6 Astra and NavMaster
on the same 3k trajectories randomly sampled from the 8k,
using the previously selected instructions.

\paragraph{VLA.}
We randomly sampled approximately 22,000 episodes from the full
VLA test split, corresponding to about half of the split.
All VLA models were evaluated on this same subset.
\subsection{Metric Implementation Details}
\paragraph{Success Rate and Oracle Success Rate.}
Let $N$ be the number of evaluated episodes, $\mathbf{g}_i$ the
goal position, and $\mathbf{p}_{i,t}$ a recorded position along
the executed trajectory. Let $d_i^{\mathrm{end}}$ be the 3D
Euclidean distance from the final position to $\mathbf{g}_i$,
and let $\Delta\theta_i$ be the absolute wrapped yaw error at
the endpoint. VLA success requires
\begin{equation}
\mathrm{SR}_{\mathrm{VLA}} =
\frac{1}{N}\sum_{i=1}^{N}
\mathbf{1}\!\left[
d_i^{\mathrm{end}} < 0.5\,\mathrm{m}
\;\land\; \Delta\theta_i < \pi/4
\right].
\end{equation}
For VLN, we report SR and OSR at distance thresholds
$\tau \in \{1.0, 1.5\}\,\mathrm{m}$:
\begin{align}
\mathrm{SR}_{\tau}
&= \frac{1}{N}\sum_{i=1}^{N}
   \mathbf{1}\!\left[d_i^{\mathrm{end}} \le \tau\right],\\
\mathrm{OSR}_{\tau}
&= \frac{1}{N}\sum_{i=1}^{N}
   \mathbf{1}\!\left[
   \min_t \|\mathbf{p}_{i,t}-\mathbf{g}_i\|_2 \le \tau
   \right].
\end{align}
Navigation Error (NE) is the mean endpoint distance
$N^{-1}\sum_{i=1}^{N} d_i^{\mathrm{end}}$.

\begin{figure*}[t]
    \centering
    \includegraphics[width=\textwidth]{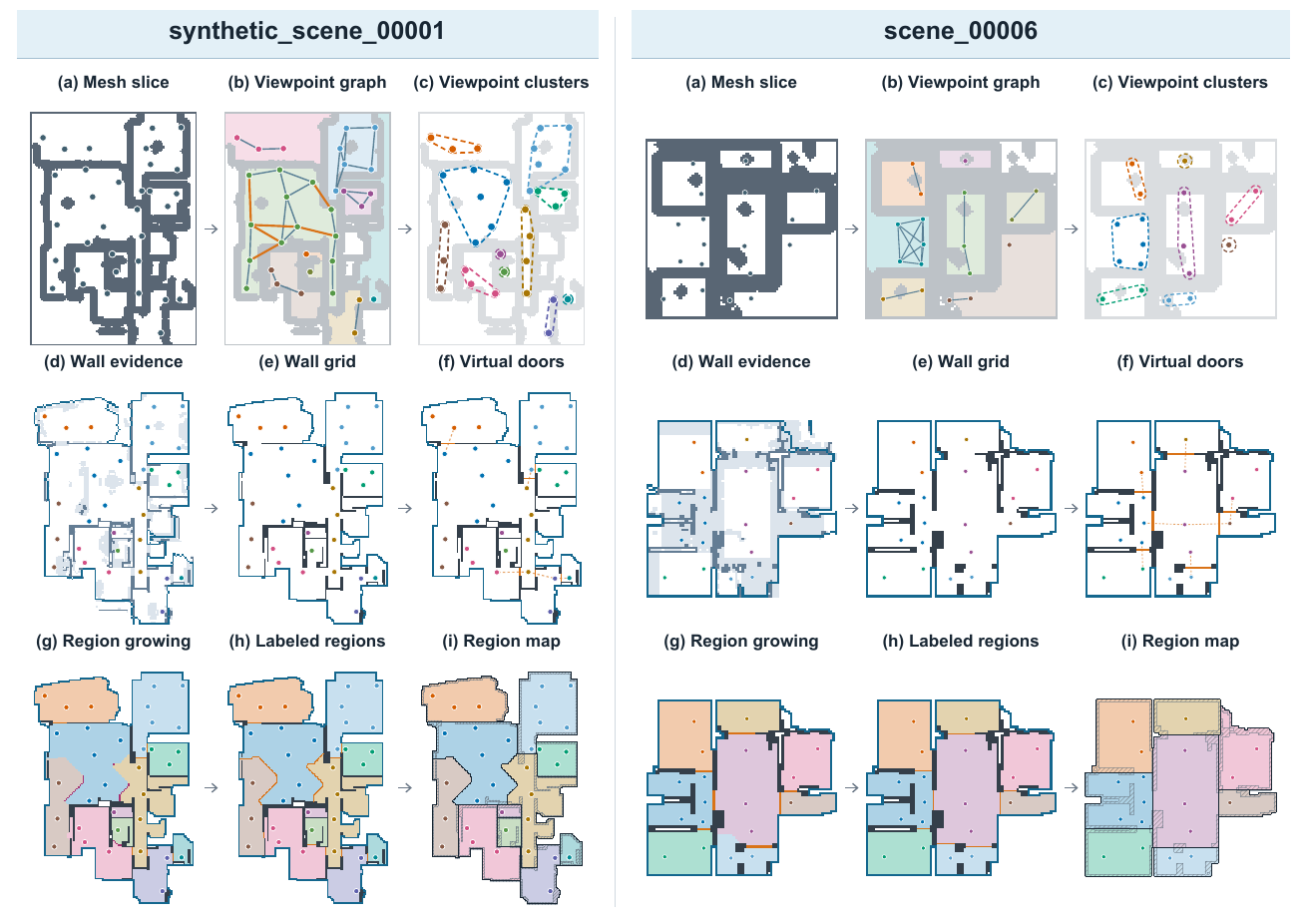}
    \caption{\textbf{Viewpoint clustering and spatial region construction.}
    Panels (a)--(c) illustrate viewpoint
    clustering for cross-region route sampling, and (d)--(i) depict the
    construction of the room-scale spatial region map used by RoomSR.
    Dashed outlines in (c) enclose viewpoint clusters, blue lines in (d)
    mark the exterior contour, orange segments in (f) indicate virtual doors,
    and colors in (i) denote distinct regional labels. All panels within each
    scene share the same spatial scale.}
    \label{fig:roomsr_pipeline}
\end{figure*}

\paragraph{Normalized Dynamic Time Warping.}
For VLN, we compute spatial nDTW from the sequences of 3D
positions. For VLA, we combine spatial nDTW
($\mathrm{nDTW}_{\mathrm{s}}$) and rotational nDTW
($\mathrm{nDTW}_{\mathrm{r}}$), computed from position and yaw
sequences, respectively. For each episode, let $L$ and $\Theta$
be the reference path length and cumulative yaw rotation.
We use the VLA dataset means $\bar{L}=1.55\,\mathrm{m}$ and
$\bar{\Theta}=0.93\,\mathrm{rad}$ to compute the weights
$w_{\mathrm{s}}=L/\bar{L}$ and
$w_{\mathrm{r}}=\Theta/\bar{\Theta}$. The resulting score is
\begin{equation}
\mathrm{nDTW}_{\mathrm{VLA}} =
\frac{
w_{\mathrm{s}}\mathrm{nDTW}_{\mathrm{s}} +
w_{\mathrm{r}}\mathrm{nDTW}_{\mathrm{r}}
}{
w_{\mathrm{s}} + w_{\mathrm{r}}
}.
\end{equation}

\paragraph{Collision Rate and Collision Step Ratio.}
Collision Rate (CR) is the fraction of episodes with at least one collision. For VLN, let $T_i$ be the number of decision steps in episode $i$ and $C_i$ the number of those steps marked as colliding. The Collision Step Ratio (CSR) is
\begin{equation}
\mathrm{CSR} = \frac{1}{N}\sum_{i=1}^{N}\frac{C_i}{T_i}.
\end{equation}

\paragraph{Room Success Rate.}
We compute RoomSR using Eq.~\eqref{eq:roomsr} of the main paper. The following subsection details the region assignment and illustrates how RoomSR complements distance-based SR.

\subsection{RoomSR Implementation and Illustration}
\label{sec:roomsr_implementation}

\paragraph{Viewpoint clustering.}
To partition each indoor layout into room-scale groups while preventing
expansive open spaces from collapsing into a single cluster, a
representative 2D free-space slice is first extracted from the collision
mesh.
Starting from the height of the highest camera viewpoint, we scan upward
to project $30\,\mathrm{cm}$ horizontal slices onto a $12\,\mathrm{cm}$
occupancy grid and select the slice containing the largest number of
4-connected free-space regions of at least $2\,\mathrm{m}^2$.
Within each region, viewpoint pairs linked by a shortest traversable path
of at most $4\,\mathrm{m}$ are connected into a graph whose connected
components form candidate viewpoint clusters.
To subdivide large open areas, any component with at least eight
viewpoints and an obstacle-aware geodesic diameter exceeding
$5.5\,\mathrm{m}$ is further split via geodesic $k$-center clustering
(Fig.~\ref{fig:roomsr_pipeline}(a)--(c)).

\begin{table}[t]
    \centering
    \caption{AeroVLA training settings.}
    \begin{tabular}{@{}lc@{}}
        \toprule
        \textbf{Parameter} & \textbf{Value} \\
        \midrule
        Batch Size     & 128 \\
        Learning Rate & 2e-4 \\
        LoRA Rank      & 64 \\
        Training Steps & 220k \\
        GPU & 8 $\times$ RTX 4090 (48GB) \\
        \bottomrule
    \end{tabular}
    \label{tab:aerovla}
\end{table}

\begin{table}[t]
    \centering
    \caption{$\pi_{0.5}$ training settings.}
    \begin{tabular}{@{}lc@{}}
        \toprule
        \textbf{Parameter} & \textbf{Value} \\
        \midrule
        Batch Size     & 560 \\
        Learning Rate & 2.5e-5 \\
        LoRA Rank (VLM) & 16 \\
        LoRA Rank (Action Expert) & 32 \\
        Training Steps & 50k \\
        GPU           & $4 \times$ A100 (80GB) \\
        \bottomrule
    \end{tabular}
    \label{tab:pi05}
\end{table}

\begin{table}[t]
    \centering
    \caption{WorldVLN training settings.}
    \begin{tabular}{@{}lc@{}}
        \toprule
        \textbf{Parameter} & \textbf{Value} \\
        \midrule
        Batch Size    & 128 \\
        Learning Rate               & 1e-5 \\
        Learning Rate (Action Head) & 3e-5 \\
        LoRA Enabled                & False \\
        Epochs        & 3 \\
        GPU          & $4 \times$ A100 (80GB) \\
        \bottomrule
    \end{tabular}
    \label{tab:worldvln}
\end{table}

\paragraph{Spatial region construction.}

Constructing a dense, room-scale region map from the discrete viewpoint
clusters proceeds in four stages (Fig.~\ref{fig:roomsr_pipeline}(d)--(i)).
First, structural boundaries are recovered by identifying interior wall
cells occupied in at least three of four horizontal slices and extracting
the exterior contour from the union of slices near the floor and ceiling;
these two sources of wall evidence are then merged and cleaned into a
unified wall grid (Fig.~\ref{fig:roomsr_pipeline}(d)--(e)).
Second, to prevent region labels from leaking across open doorways, the
closest mutually visible, approximately axis-aligned viewpoint pair is
identified for each cluster pair, and a virtual door is placed along the
shortest horizontal or vertical wall-to-wall cut (up to 15 cells) that
blocks their direct route while preserving intra-cluster connectivity
(Fig.~\ref{fig:roomsr_pipeline}(f)).

Third, camera viewpoints seed simultaneous 4-neighbor region growing with
one label per cluster (Fig.~\ref{fig:roomsr_pipeline}(g)), after which
contested cells are resolved on a finer $6\,\mathrm{cm}$ grid so that
each 4-connected component of the resulting free-space partition receives
a distinct regional label (Fig.~\ref{fig:roomsr_pipeline}(h)).
Finally, regional labels are extended across enclosed gaps and wall cells
with shared boundaries aligned, yielding the final room-scale spatial
region map (Fig.~\ref{fig:roomsr_pipeline}(i)).

\paragraph{Endpoint assignment and boundary handling.}
For episode $i$, both the predicted endpoint $\hat{\mathbf{p}}_i$ and
ground-truth goal $\mathbf{g}_i$ are transformed into the scene
coordinate frame, and their horizontal coordinates query the regional
mapping $\rho_i$ on the $6\,\mathrm{cm}$ grid.
Following Eq.~\eqref{eq:roomsr} of the main paper, an episode succeeds
under RoomSR when both positions share the same non-empty regional label,
with regional boundaries defined by interior walls, virtual doorways, and
open-space partitions rather than Euclidean spheres.
Positions outside the grid, within walls or in unlabeled cells are assigned $\emptyset$,
and only episodes from scenes with a valid spatial region map are
included in the RoomSR denominator.

\section{Baseline and NavMaster Implementation}

\subsection{Baseline Adaptation and Implementation Details}

\begin{figure*}
    \centering
    \includegraphics[height=0.93\textheight]{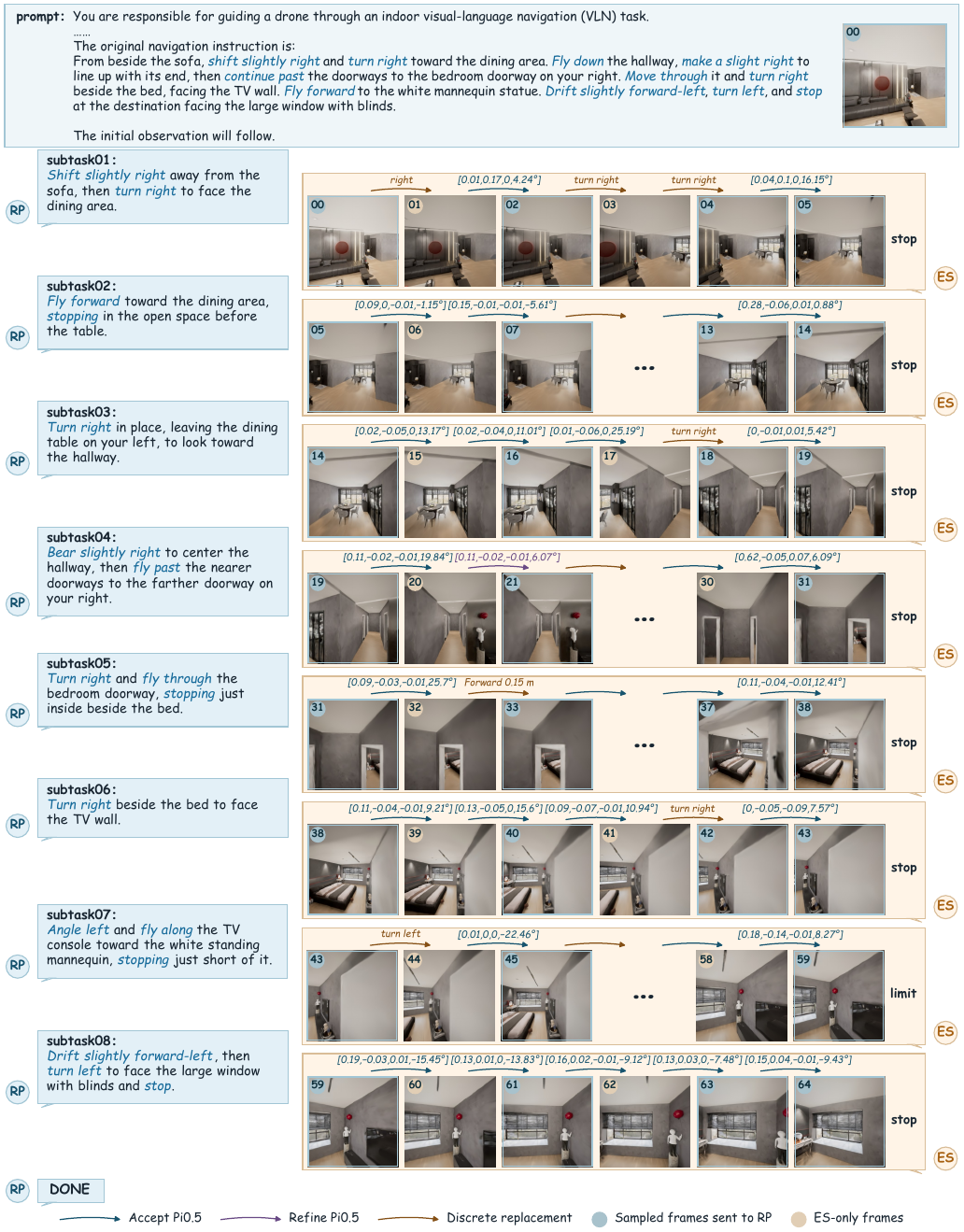}
    \caption{\textbf{NavMaster inference rollout.} The four values above continuous-action arrows denote forward, rightward, and upward displacements in meters, followed by rightward yaw rotation in degrees. Negative values indicate motion in the opposite direction for the corresponding component.}
    \label{fig:navmaster_rollout}
\end{figure*}

\begin{table}[t]
    \centering
    \caption{StreamVLN training settings for VLN and VLA.}
    \begin{tabular}{@{}lc@{}}
        \toprule
        \textbf{Parameter} & \textbf{Value} \\
        \midrule
        Batch Size                 & 24 \\
        Learning Rate              & 1e-4 \\
        LoRA Rank                  & 32 \\
        Training Steps (VLN / VLA) & 30k / 120k \\
        GPU & 8 $\times$ RTX 4090 (48GB) \\
        \bottomrule
    \end{tabular}
    \label{tab:streamvln}
\end{table}

\begin{table}[t]
    \centering
    \caption{JanusVLN training settings.}
    \begin{tabular}{@{}lc@{}}
        \toprule
        \textbf{Parameter} & \textbf{Value} \\
        \midrule
        Batch Size             & 8 \\
        Learning Rate (LoRA)   & 1e-4 \\
        Learning Rate (Mergers)& 1e-5 \\
        LoRA Rank              & 32 \\
        Training Steps         & 126k \\
        GPU & 8 $\times$ RTX 4090 (48GB) \\
        \bottomrule
    \end{tabular}
    \label{tab:janusvln}
\end{table}

\begin{table}[t]
    \centering
    \caption{Uni-NaVid training settings.}
    \begin{tabular}{@{}lc@{}}
        \toprule
        \textbf{Parameter} & \textbf{Value} \\
        \midrule
        Batch Size                & 24 \\
        Learning Rate (LoRA)      & 1e-4 \\
        Learning Rate (Projector) & 1e-5 \\
        LoRA Rank                 & 32 \\
        Training Steps         & 42k \\
        GPU & 8 $\times$ RTX 4090 (48GB) \\
        \bottomrule
    \end{tabular}
    \label{tab:uninavid}
\end{table}

\paragraph{AeroVLA}
Initialized from OpenVLA-7B, we adapt AeroVLA from dual-view (front and downward) inputs to our single-camera FPV setup by feeding only the current RGB frame with the subtask instruction and a text-formatted relative 4-DoF pose ($x, y, z, \sin(\text{yaw}), \cos(\text{yaw})$). Replacing its 3-axis actions and two-frame \texttt{LAND} label, the model autoregressively predicts 4-DoF local increments ($\Delta x, \Delta y, \Delta z, \Delta\text{yaw}$) quantized into 99 quantile-bounded bins ($0\text{--}98$), appending \texttt{STOP} only on the final frame. We jointly optimize LoRA adapters and the multimodal projector via causal language modeling loss (Table~\ref{tab:aerovla}).

\paragraph{$\pi_{0.5}$}
Starting from \texttt{pi05\_base}, we adapt our single-camera FPV stream to $\pi_{0.5}$'s multi-view interface by assigning the current frame and fixed instruction-start reference frame to the first two visual slots while zero-masking the third. The 7-D relative pose ($x, y, z, \text{roll}, \text{pitch}, \sin(\text{yaw}), \cos(\text{yaw})$) is quantile-normalized and discretized into language tokens alongside the instruction. Using flow matching, the policy predicts 10-step chunks of continuous 6-DoF local increments ($\Delta x, \Delta y, \Delta z, \Delta\text{roll}, \Delta\text{pitch}, \Delta\text{yaw}$), zero-padded to 32 dimensions during training, while updating dual-branch LoRA adapters, the vision encoder, and I/O projections (Table~\ref{tab:pi05}).

\paragraph{WorldVLN}
We adapt WorldVLN by fine-tuning only its pretrained latent-to-action decoder (Adapter, TSformer, and linear Action Head) while freezing the InfinityStar-8B world backbone, T5 text encoder, and video VAE. FPV clips pass through the frozen VAE, whose intermediate decoder features are projected by the Adapter and modeled by the TSformer over a 4-frame sliding window (stride~1); the Action Head then regresses 3 consecutive 6-DoF delta actions ($\Delta\text{yaw}, \Delta\text{pitch}, \Delta\text{roll}, t_x, t_y, t_z$) via weighted MSE loss. Without LoRA, we warm up only the Action Head in epoch~1 before jointly fine-tuning the full action decoder in subsequent epochs (Table~\ref{tab:worldvln}).

\paragraph{StreamVLN}
Starting from the released StreamVLN v1.3 checkpoint, we adapt the policy to our single-camera FPV stream by fine-tuning separate LoRA adapters for VLN and VLA while retaining its streaming dialogue format with up to four sampled history frames. Both variants predict actions from our nine-action discrete UAV vocabulary $\mathcal{A}_{\text{discrete}}$, with each observation supervising up to four consecutive actions in VLN and a single action in VLA, where VLA draws visual history from the active subtask and uses \texttt{STOP} as the terminal action label. Only the LoRA adapters are updated via causal language modeling loss, with the SigLIP vision encoder and multimodal projector kept frozen (Table~\ref{tab:streamvln}).

\paragraph{JanusVLN}
Initialized from JanusVLN-Extra, we adapt the model to single-camera FPV navigation by conditioning on the instruction, current observation, and up to eight history frames to autoregressively predict one discrete action from $\mathcal{A}_{\text{discrete}}$ at each decision step. We jointly optimize language-model LoRA adapters and the visual and spatial mergers via causal language modeling loss while freezing the visual backbone and VGGT (Table~\ref{tab:janusvln}). Under our compute constraints, reproduction is limited to a batch size of 8, whereas the original JanusVLN-Extra training ran on 64 H20 GPUs; as the authors note that batch size substantially affects performance, this smaller batch likely contributes to the weaker navigation results observed here.

\paragraph{Uni-NaVid}
Starting from the released Uni-NaVid-7B checkpoint, we condition the model on the navigation instruction and action-aligned FPV keyframes accumulated up to the current observation, preserving its native memory compression for histories exceeding 64 frames. At each step, the policy autoregressively predicts the next four actions from $\mathcal{A}_{\text{discrete}}$, padding shorter remaining target sequences with \texttt{STOP}. Using causal language modeling loss, we jointly fine-tune language-model LoRA adapters and the multimodal projector while keeping the EVA-ViT encoder and base language-model weights frozen (Table~\ref{tab:uninavid}).

\paragraph{GPT-6 Astra}
We limit GPT-6 Astra to 64 inference steps per VLN episode.
Figure~\ref{fig:astra_nav_prompt} shows the system prompt used to evaluate GPT-6 Astra on the VLN task.

\subsection{NavMaster Inference Procedure and Prompts}
\label{sec:navmaster_inference}

\paragraph{Subtask budget and observation sampling.}
Each subtask is limited to 16 execution decisions. If the budget is
exhausted without a local \texttt{stop}, the execution system returns
control to the RP with status \texttt{limit}. For either status, we
sample every other observation starting from the initial frame of the
subtask and append the final frame if it has not already been selected.

\begin{figure*}[p]
    \centering
    \includegraphics[
        width=0.96\textwidth,
        keepaspectratio
    ]{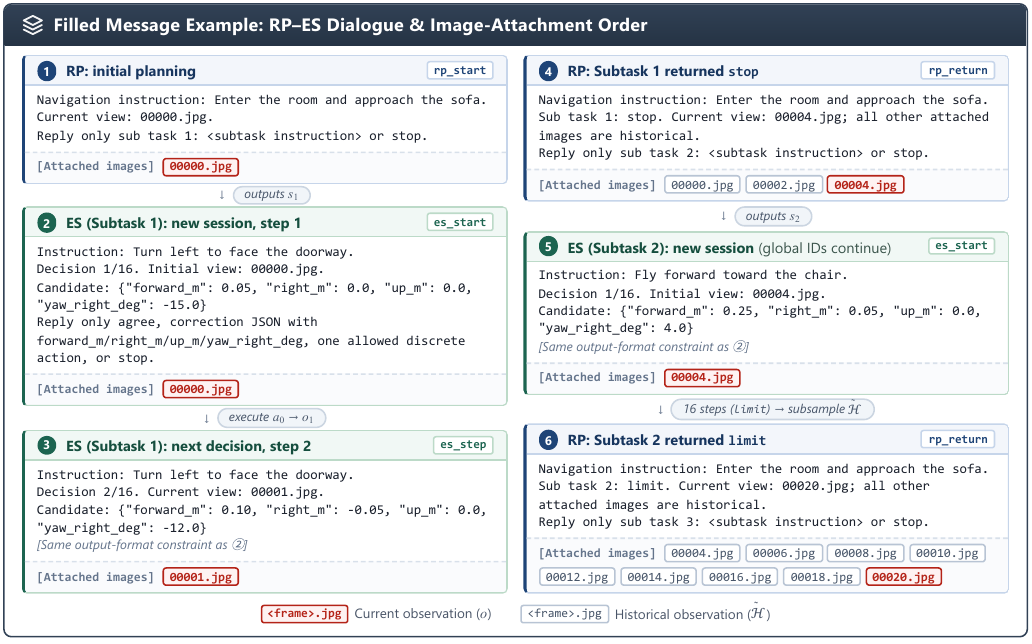}
    \caption{Example dialogue and image attachment order.}
    \label{fig:supp_message_examples}

    \vspace{0.38em}

    \includegraphics[
        width=0.96\textwidth,
        keepaspectratio
    ]{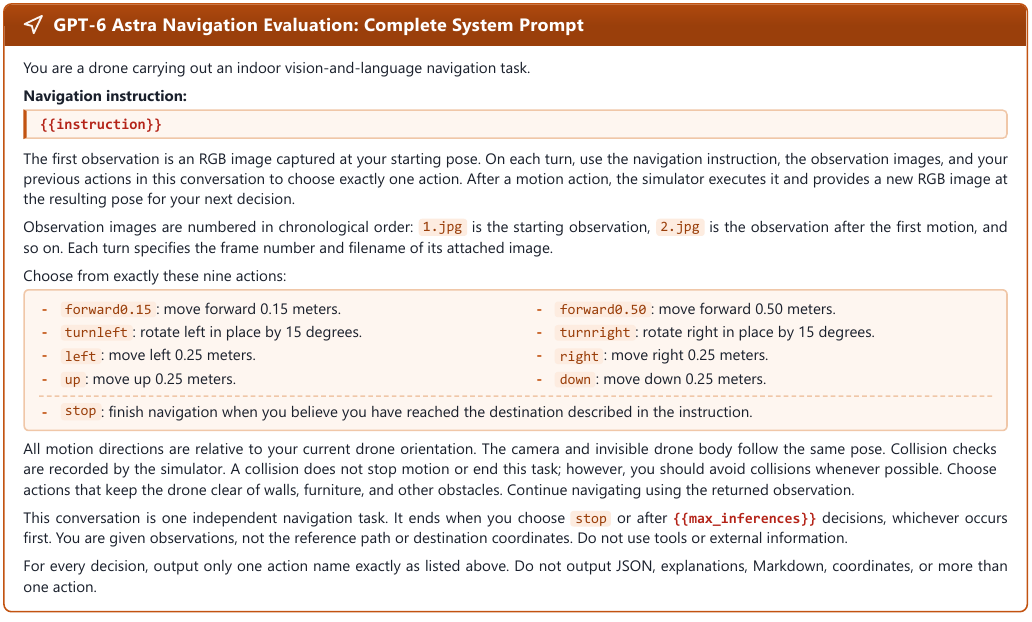}
    \caption{System prompt for GPT-6 Astra navigation evaluation.}
    \label{fig:astra_nav_prompt}
\end{figure*}

\begin{figure*}[t]
    \centering
    \includegraphics[width=\textwidth]{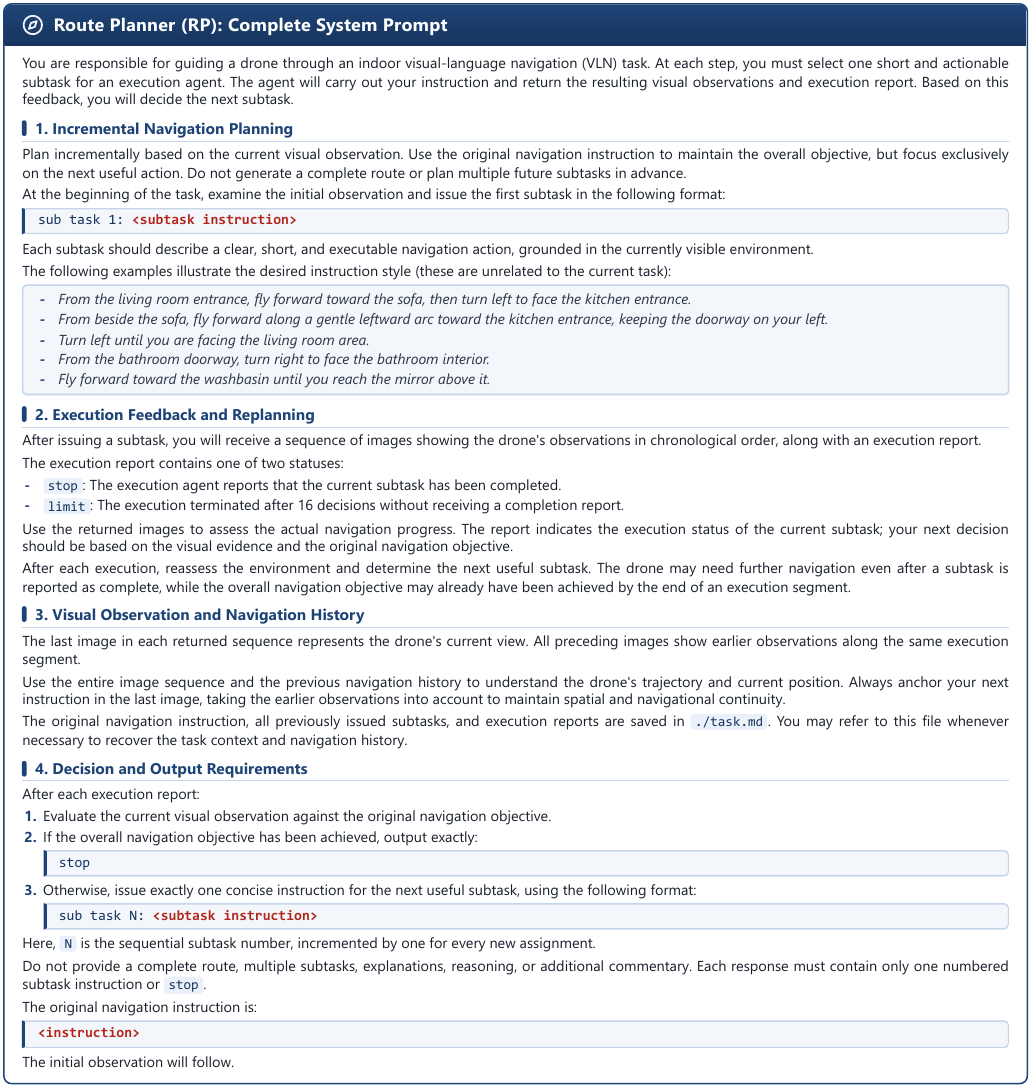}
    \caption{Route Planner (RP) system prompt.}
    \label{fig:supp_rp_prompt}
\end{figure*}

\begin{figure*}[p]
    \centering
    \includegraphics[width=\textwidth]{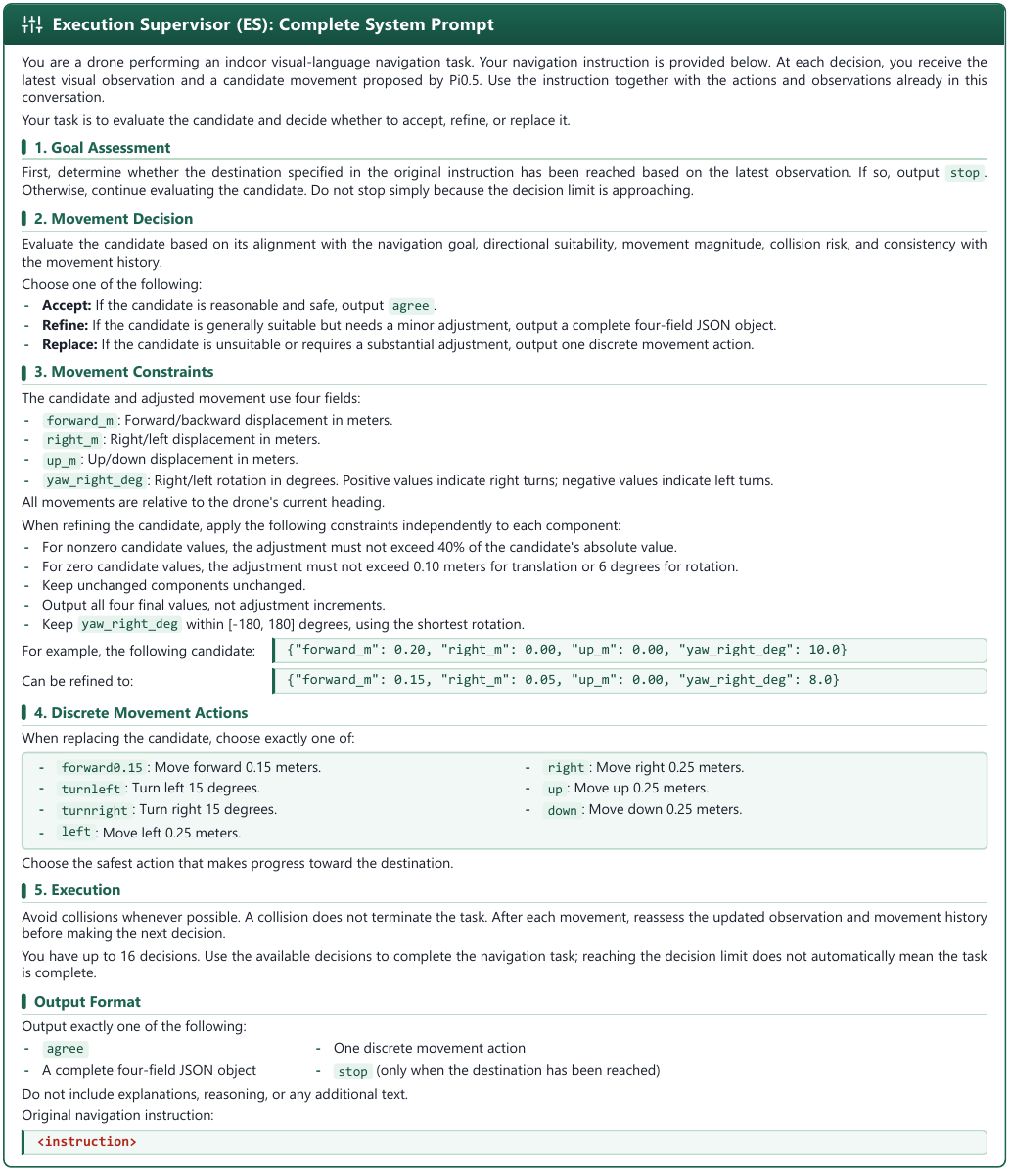}
    \caption{Execution Supervisor (ES) system prompt.}
    \label{fig:supp_es_prompt}
\end{figure*}

\paragraph{Prompts and dialogue examples.}
Figures~\ref{fig:supp_rp_prompt} and~\ref{fig:supp_es_prompt} provide the
system prompts for the RP and ES, respectively. The RP maintains one
conversation throughout the episode, while the ES starts a new session
for each subtask. Figure~\ref{fig:supp_message_examples} illustrates the
message format and image attachment order. In the full rollout
(Fig.~\ref{fig:navmaster_rollout}), the first subtask returns frames
00, 02, 04, and 05. The seventh subtask reaches the decision limit at
frame 59, after which the RP issues the next subtask.

\subsection{Inference Cost}
We evaluated GPT-6 Astra and NavMaster through Codex using two Pro subscriptions at US\$200 each. The evaluations took approximately three weeks. Table~\ref{tab:inference_cost} reports mean token usage and estimated cost per episode.

\begin{table}[t]
  \centering
  \caption{Mean token usage and estimated cost per episode. NavMaster uses GPT-6 Astra for RP and GPT-6.1 Sol for ES. The NavMaster row sums usage and estimated cost across both components.}
  \label{tab:inference_cost}
  \begin{tabular}{@{}lccc@{}}
    \toprule
    Method &
\begin{tabular}[c]{@{}c@{}}
  Input (k) \\
  Uncached/cached
\end{tabular} &
\begin{tabular}[c]{@{}c@{}}
  Output \\
  (k)
\end{tabular} &
\begin{tabular}[c]{@{}c@{}}
  Est.\ cost \\
  (US\$)
\end{tabular} \\
    \midrule
    GPT-6 Astra      & 40.9/612.7          & 3.5          & 1.197 \\
    
    \quad RP         & 24.5/140.1          & 3.1          & 0.540 \\
    \quad ES         & 119.7/639.5         & 2.2          & 0.325 \\
    NavMaster & 144.2/779.6 & 5.3 & 0.865 \\
    \bottomrule
  \end{tabular}
\end{table}

\end{document}